\documentclass[letterpaper]{article} 
\usepackage[preprint]{aaai2027}  
\usepackage[hyphens]{url}  
\usepackage{graphicx} 
\usepackage{natbib}  
\usepackage{caption} 
\usepackage{booktabs}
\usepackage{algorithmic}
\usepackage{algorithm}
\usepackage{multirow}
\usepackage{makecell}
\usepackage{array}
\usepackage{tabularx}

\usepackage{amsmath}
\usepackage{amssymb}
\usepackage{mathtools}
\usepackage{amsthm}
\usepackage{xspace}
\usepackage[capitalize,noabbrev]{cleveref}

\newtheorem{proposition}{Proposition}

\newcommand{\rawcv}{\textsc{RawBalance-CV}\xspace}
\newcommand{\gcpcv}{\textsc{GCP-CV}\xspace}

\title{Beyond Holdout Geometry: Graph-Context Profiling for Spatial GNN Validation}
\author{
    Minwei Zhao\textsuperscript{\rm 1},
    Sitao Fang\textsuperscript{\rm 1},
    Stephen Law\textsuperscript{\rm 4},
    Guangyu Xiang\textsuperscript{\rm 2},\\
    Dailuo Zhang\textsuperscript{\rm 1},
    Yunlei Su\textsuperscript{\rm 1},
    Jiawang Du\textsuperscript{\rm 1},
    Cai Wu\textsuperscript{\rm 1,3}\corresponding
}
\affiliations{
    \textsuperscript{\rm 1}Urban Governance and Design Thrust, The Hong Kong University of Science and Technology (Guangzhou), Guangzhou, China\\
    \textsuperscript{\rm 2}Data Science and Analytics Thrust, The Hong Kong University of Science and Technology (Guangzhou), Guangzhou, China\\
    \textsuperscript{\rm 3}Computational Media and Arts Thrust, The Hong Kong University of Science and Technology (Guangzhou), Guangzhou, China\\
    \textsuperscript{\rm 4}Department of Geography and Resource Management, The Chinese University of Hong Kong, Hong Kong SAR, China\\
    \{m.zhao, sfang514, gxiang190, dzhang258, ysu186, jdu146\}@connect.hkust-gz.edu.cn, stephenlaw@cuhk.edu.hk, caiwu@hkust-gz.edu.cn
}

\begin{document}
\maketitle
\begin{abstract}
In spatially explicit machine learning, spatial GNNs are commonly evaluated using random-node or spatial cross-validation. Yet choosing a spatial validation design does not uniquely determine the folds: different assignments can satisfy the same spatial constraints, a variation that existing research does not systematically profile.
On a fixed known graph, these assignments determine not only where labels are withheld but also which topology-aligned neighborhood covariates are exposed to held-out nodes through message passing. We examine this variation within a controlled distributed multi-block setting, where each fold contains several spatially separated but locally compact patches. Even among assignments comparable in fold size, spatial geometry, graph contact, and raw-covariate shift, train--test graph-context discrepancy can differ substantially. We introduce \gcpcv, a label-free validation design that profiles this residual variation to test whether model comparisons hold across admissible splits. It generates a pool of candidate fold assignments that meet the spatial requirements, then freezes two closely matched splits before any predictions, one with low graph-context discrepancy and one with high discrepancy, for comparison. Across four spatial graphs and five bank seeds per graph, all 20 experiments yield strict matches, with a median context ratio of $4.189\times$. Reassigning node positions on the fixed graph within fold-contact strata while keeping each node's features, target, and fold intact removes a median 69.3\% of pair-level log separation, indicating that much of the contrast arises from the observed covariate--graph alignment. Predictive consequences are conditional: comparing the low-context and high-context splits reveals margin-aware model-ranking changes in Boston and India, but not in London or NatRegimes. These results show that conventional spatial split descriptors do not fully characterize the information available to a GNN at held-out nodes. Evaluation on fixed, observed spatial graphs should therefore profile graph context alongside geometry, graph contact, and raw-covariate shift.
\end{abstract}

\begin{links}
    \link{Code and Supplementary Material}{https://github.com/MinweiZhao/GCP-CV}
\end{links}
\section{Introduction}
\label{sec:intro}

\begin{figure}[t]
\centering
\includegraphics[width=\columnwidth]{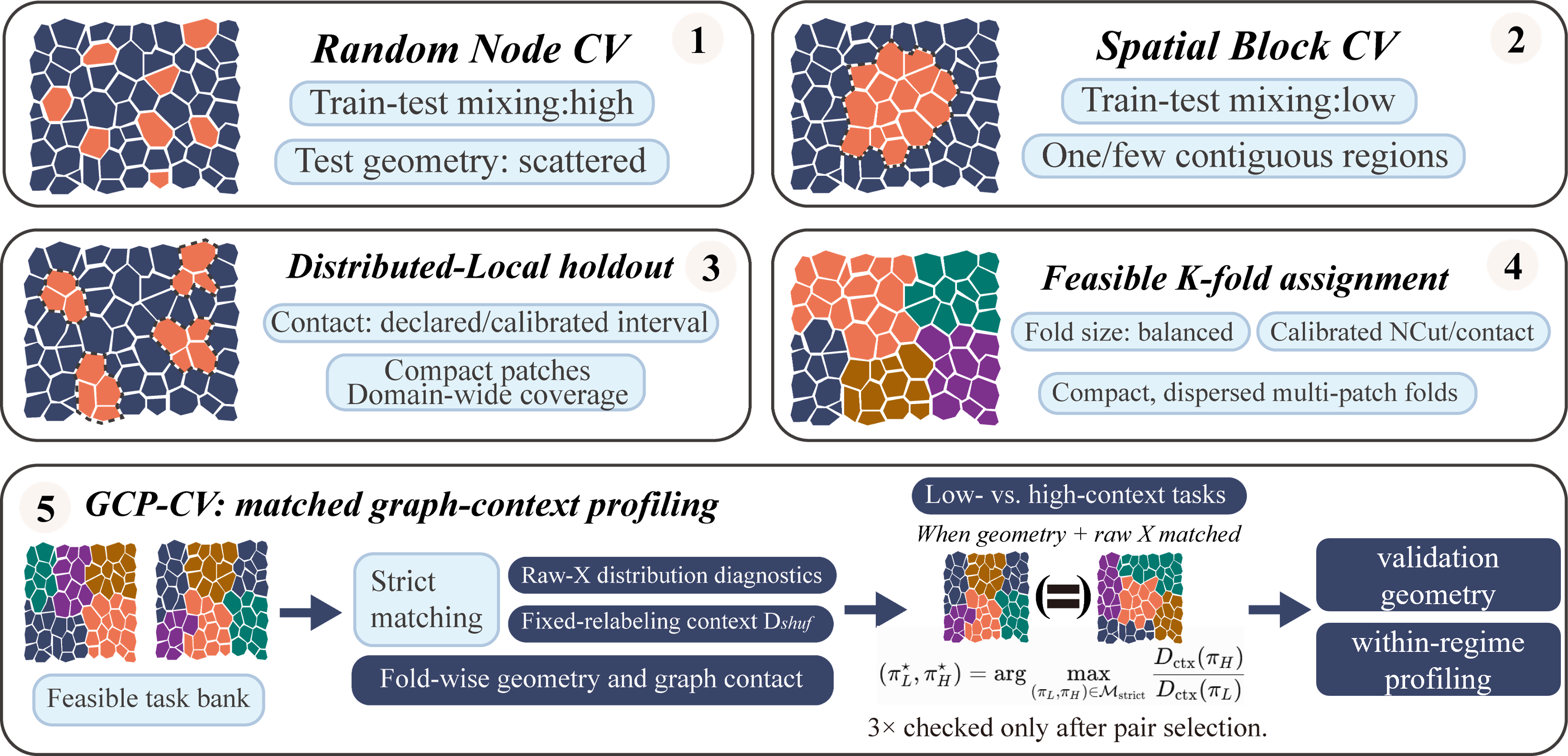}
\caption{Common validation geometries and the controlled setting studied here. Within distributed multi-block folds, multiple assignments can satisfy the same spatial constraints. \gcpcv profiles their graph-context discrepancy and freezes a nuisance-matched low/high pair before evaluation.}
\label{fig:cv-teaser}
\end{figure}

Spatial GNNs on georeferenced urban and regional networks \citep{zhao2026ustgnn,zhao2026commuting} are commonly evaluated using random-node or spatially structured cross-validation. Random-node splits approximate interpolation among scattered observations, whereas spatially structured splits withhold geographically coherent regions to assess transfer across space \citep{roberts2017cross,rolf2024icml-position}. Choosing a spatial validation design, however, does not uniquely determine the folds: different assignments can satisfy the same constraints on spatial compactness, coverage, fold size, and train--test separation, leaving within-design variation unexamined. We study this variation in a controlled distributed multi-block setting on a fixed known graph, where each fold withholds several spatially separated, locally compact patches such as scattered urban neighborhoods (distributed-local holdout; Figure~\ref{fig:cv-teaser}).
\begin{figure*}[t]
\centering
\includegraphics[width=\textwidth]{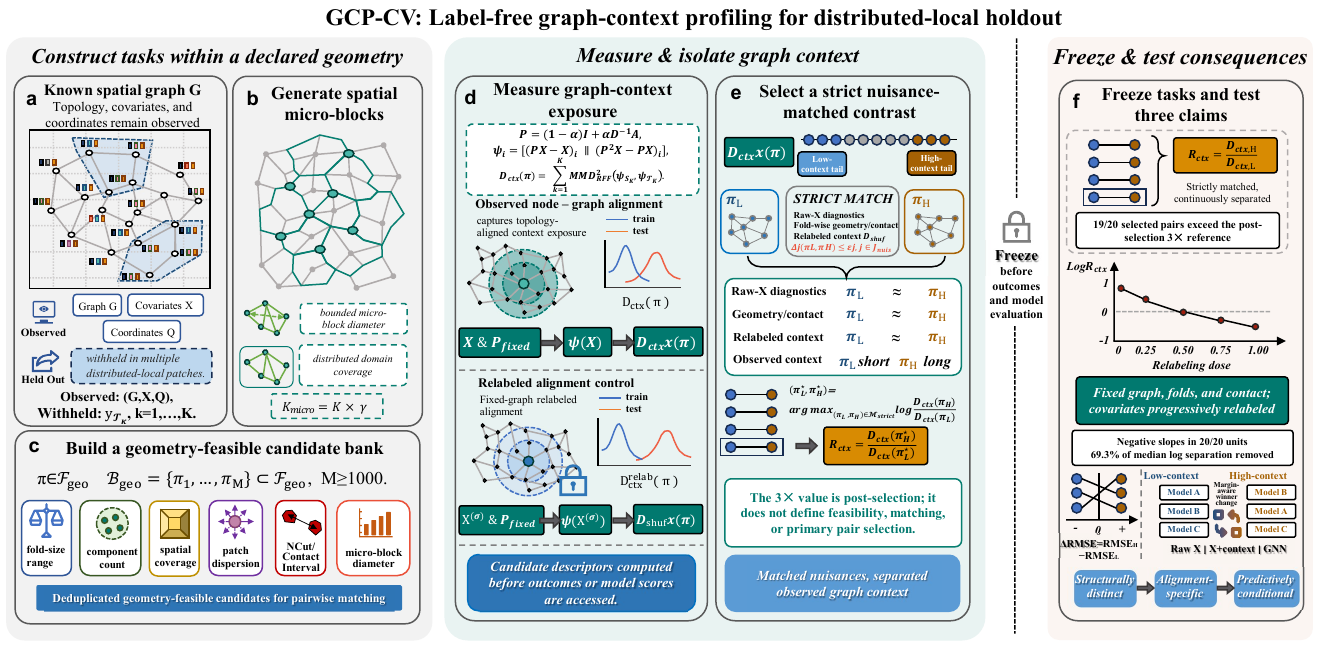}
\caption{\gcpcv constructs and profiles geometry-feasible assignments, freezes a strictly nuisance-matched low/high-context pair, and tests its alignment specificity and predictive consequences.}
\label{fig:method-schematic}
\end{figure*}

Within this spatial-validation setting, holdout geometry does not fully specify the evaluation task on a known graph. Message passing aggregates features from neighboring nodes along graph edges \citep{kipf2017gcn,velickovic2018gat}. Consequently, two fold assignments can be comparable in patch compactness, spatial coverage, fold size, train--test contact, and raw-covariate distributions, yet differ in how much these aggregated neighborhood features shift between training and test nodes. We refer to the aggregated neighborhood features as graph context, call their train--test distributional shift graph-context discrepancy, and test whether conventional split descriptors capture it.

Deployment requirements first determine the appropriate validation class \citep{mila2022nearest,brenning2026targetweighted}; graph-context discrepancy is then profiled among admissible assignments within that class. This raises two questions: after spatial geometry, graph contact, and raw-covariate shift are held comparable, does substantial graph-context discrepancy remain, and when does it change reported predictive risk or model ranking?

\gcpcv addresses both questions through controlled graph-context profiling (Figure~\ref{fig:method-schematic}). Within the declared distributed multi-block setting, it constructs geometry-feasible assignments, scores their graph-context discrepancy, and searches the low- and high-context tails for pairs matched on raw covariates, fold-wise geometry and contact, and fixed-graph relabeled-context discrepancy. Selecting the strict match with the largest continuous context ratio and freezing both splits before outcomes or model scores are accessed complements single-split benchmarks \citep{hu2020ogb} with a pre-evaluation stress test of ranking stability.

This paper makes three contributions. First, it identifies graph context as a distinct dimension of variation across fold assignments within the same declared spatial-validation class, even when those assignments are comparable in geometry, graph contact, and raw-covariate distributions. Second, it introduces \gcpcv, a label-free validation design that generates a pool of geometry-feasible candidate splits and selects a nuisance-matched low/high-context pair before model evaluation. Third, through covariate relabeling, alternative propagation operators, and multi-architecture benchmarks, it shows that this contrast depends on the observed covariate--graph alignment while its impact on predictive risk and model selection is task dependent.

\section{Graph-Context Profiling for Known-Graph Evaluation}
\label{sec:method}

\subsection{Evaluation Setting}

Let $\mathcal{G}=(\mathcal{V},\mathcal{E})$ be a fixed spatial neighborhood graph with $N=|\mathcal{V}|$ georeferenced nodes and edges defined by geographic contiguity or local proximity. All node covariates $X\in\mathbb{R}^{N\times d}$, coordinates $Q\in\mathbb{R}^{N\times 2}$, and graph edges are observed throughout; only held-out labels $y_{\mathcal{T}_k}$ are masked when fold $k$ is evaluated. A $K$-fold assignment (or split) $\pi=\{\mathcal{T}_k\}_{k=1}^{K}$ partitions $\mathcal{V}$ into held-out folds, with training set $\mathcal{S}_k=\mathcal{V}\setminus\mathcal{T}_k$. Each candidate split is constructed strictly without labels:
\begin{equation}
\pi=f(\mathcal{G},X,Q), \qquad f\text{ does not access }y.
\label{eq:label-free}
\end{equation}
Under distributed-local holdout, each $\mathcal{T}_k$ withholds several spatially separated, compact patches while fold size, spatial coverage, and train--test edge contact (the share of edges linking held-out and training nodes) stay within declared ranges.

\subsection{Measuring Graph-Context Discrepancy}

Graph context denotes the aggregated neighborhood covariates accessed on the observed graph, and graph-context discrepancy measures how much their distribution shifts between training and test nodes under a split $\pi$. To quantify this shift without labels or a trained model, we use a fixed, label-free graph-diffusion representation. Let $A$ and $D$ denote the adjacency and degree matrices of $\mathcal{G}$, and define the lazy propagation operator
\[
\mathbf{P}=(1-\alpha)I+\alpha D^{-1}A
\]
(with $D_{ii}^{-1}=0$ if $\deg(i)=0$). For propagation depth $L$, let $Z^{(0)}=X$, $Z^{(\ell)}=\mathbf{P}Z^{(\ell-1)}$, and $C^{(\ell)}=Z^{(\ell)}-Z^{(\ell-1)}$. Each increment records the neighborhood feature change added by one extra hop (for example, $C^{(1)}=\alpha(D^{-1}AX-X)$ contrasts immediate neighbors with the node itself). Writing $c_i^{(\ell)}$ for the $i$th row of $C^{(\ell)}$, we represent node $i$ by
\begin{equation}
\psi_i^{(L)}
=
\bigl[
c_i^{(1)}
\mathbin{\|}
\cdots
\mathbin{\|}
c_i^{(L)}
\bigr],
\label{eq:context-exposure}
\end{equation}
where $\mathbin{\|}$ denotes vector concatenation. Excluding $Z^{(0)}=X$ separates propagation-induced context shift from raw-covariate shift rather than mixing the two as in $\mathbf{P}X$.

For a train--test pair $(\mathcal{S},\mathcal{T})$, we measure graph-context discrepancy using squared RBF-MMD \citep{gretton2012kernel}, approximated by a fixed random Fourier feature map $\Phi_R$ \citep{Rahimi2007RandomFF}:
\begin{equation}
\begin{aligned}
D_{\mathrm{ctx}}(\mathcal{S},\mathcal{T})
&=
\Biggl\|
\frac{1}{|\mathcal{S}|}
\sum_{i\in\mathcal{S}}
\Phi_R\!\left(\psi_i^{(L)}\right)\\
&\qquad -
\frac{1}{|\mathcal{T}|}
\sum_{i\in\mathcal{T}}
\Phi_R\!\left(\psi_i^{(L)}\right)
\Biggr\|_2^2 .
\end{aligned}
\label{eq:context-mmd}
\end{equation}
For a $K$-fold split $\pi=\{\mathcal{T}_k\}_{k=1}^{K}$ with $\mathcal{S}_k=\mathcal{V}\setminus\mathcal{T}_k$, the split-level discrepancy sums the one-vs-rest fold discrepancies:
\begin{equation}
D_{\mathrm{ctx}}(\pi)
=
\sum_{k=1}^{K}
D_{\mathrm{ctx}}(\mathcal{S}_k,\mathcal{T}_k).
\label{eq:task-context}
\end{equation}
With $K$, propagation parameters, bandwidth rule, $\Phi_R$, and $\mathcal{G}$ fixed, $D_{\mathrm{ctx}}(\pi)$ varies solely with $\pi$ on the unchanged graph.

\begin{proposition}[Message-passing exposure witness]
\label{prop:context-witness}
For any linear readout $g_w(i)=w^\top\psi_i^{(L)}$,
\begin{equation}
\left|
\mathbb{E}_{\mathcal{S}}[g_w]
-
\mathbb{E}_{\mathcal{T}}[g_w]
\right|
\leq
\|w\|_2
\sqrt{D_{\mathrm{lin}}(\mathcal{S},\mathcal{T})},
\end{equation}
where $D_{\mathrm{lin}}(\mathcal{S},\mathcal{T})=\bigl\|\tfrac{1}{|\mathcal{S}|}\sum_{i\in\mathcal{S}}\psi_i^{(L)}-\tfrac{1}{|\mathcal{T}|}\sum_{i\in\mathcal{T}}\psi_i^{(L)}\bigr\|_2^2$.
\end{proposition}

\begin{proposition}[Raw balance need not imply graph-context balance]
\label{prop:raw-graph-separation}
There exist a known graph, node covariates, and a train--test partition with zero raw linear MMD and positive one-step context linear MMD.
\end{proposition}

\cref{prop:context-witness} bounds differences in mean linear message-passing exposure, while \cref{prop:raw-graph-separation} shows that matching raw covariates does not control that exposure. The RFF discrepancy $D_{\mathrm{ctx}}$ extends this comparison to nonlinear distributional shifts (proofs and the constructive example appear in the Supplementary Material).

The same mean-embedding argument clarifies when context shift can alter validation error. Let $R_{\mathcal{S}_k}$ and $R_{\mathcal{T}_k}$ denote fold-$k$ training and test risks for a fixed predictor on $(\mathcal{G},X)$. If the fold-$k$ training conditional risk lies within $\epsilon_k$ (up to a constant) of an RFF-kernel RKHS function of norm at most $B$ and $\delta_k$ bounds residual train--test conditional-mechanism shift, then with $\bar{\epsilon}=K^{-1}\sum_{k=1}^{K}\epsilon_k$ and $\bar{\delta}=K^{-1}\sum_{k=1}^{K}\delta_k$, the RKHS IPM inequality \citep{gretton2012kernel} and \cref{eq:task-context} give
\begin{equation}
\frac{1}{K}\sum_{k=1}^{K}
\left|R_{\mathcal{T}_k}-R_{\mathcal{S}_k}\right|
\leq
B\sqrt{\frac{D_{\mathrm{ctx}}(\pi)}{K}}
+2\bar{\epsilon}+\bar{\delta}.
\label{eq:context-risk-bound}
\end{equation}
Aggregating across folds similarly bounds the pooled out-of-fold risk gap between two splits $\pi_L$ and $\pi_H$ (Supplementary Material). Crucially, \cref{eq:context-risk-bound} is an upper bound: when predictive loss depends weakly on graph context (small $B$), large $D_{\mathrm{ctx}}(\pi)$ need not change validation error or model ranking.

\subsection{Geometry-Feasible Candidate Construction}

To build a diverse pool of splits without using outcomes, \gcpcv normalizes the coordinate domain and partitions $\mathcal{V}$ into $K\gamma$ compact spatial micro-blocks, where $\gamma$ controls spatial granularity. Assigning multiple micro-blocks to each of the $K$ folds produces held-out regions that are locally compact yet distributed across the domain. A candidate split is admitted only when every fold satisfies three constraint groups: balanced fold size, distributed-patch geometry (bounded patch diameter, domain coverage, inter-patch dispersion, and at least two disconnected patches), and graph-boundary contact (normalized cut and cross-fold edge share). Let $s(\pi)$ collect the fold sizes and $g(\pi)$ collect the fold-wise geometry and contact descriptors. Given their admissible regions $\mathcal{S}_{\mathrm{size}}$ and $\mathcal{C}_{\mathrm{geo}}$, the geometry-feasible set is
\begin{equation}
\mathcal{F}_{\mathrm{geo}}=\left\{\pi:\;s(\pi)\in\mathcal{S}_{\mathrm{size}},\;g(\pi)\in\mathcal{C}_{\mathrm{geo}}\right\}.
\label{eq:feasible-bank}
\end{equation}

Starting from balanced micro-block assignments, the generator explores reallocations using raw-balance tie-breaking and context-guided local swaps to broaden candidate diversity, retaining only proposals in $\mathcal{F}_{\mathrm{geo}}$ and removing duplicates to form a candidate bank $\mathcal{B}_{\mathrm{geo}}\subseteq\mathcal{F}_{\mathrm{geo}}$. Normalized cut and cross-fold contact are constrained to intervals calibrated from label-free reference splits rather than minimized, preventing folds from collapsing into a single contiguous block.

Bank admission in \cref{eq:feasible-bank} depends only on fold size, spatial geometry, and graph contact; raw-covariate and context scores simply guide search across feasible splits before entering pairwise matching and low/high selection (full thresholds and pseudocode appear in the Supplementary Material).

\subsection{Nuisance Matching, Pair Selection, and Controls}
To isolate graph context from confounding split properties (hereafter nuisance descriptors), each candidate $\pi\in\mathcal{B}_{\mathrm{geo}}$ is profiled on three nuisance groups alongside observed $D_{\mathrm{ctx}}(\pi)$: (i) raw-covariate shift (linear MMD, energy distance, multi-bandwidth RBF-MMD, and maximum single-feature shift), (ii) sorted fold-level geometry and edge-contact descriptors, and (iii) baseline context discrepancy after a fixed random permutation of covariates over the unchanged graph, which controls for purely topological mask differences independent of real feature--graph alignment. Let $q_{.20}$ and $q_{.80}$ denote the empirical 20th and 80th percentiles of $\log D_{\mathrm{ctx}}$ within $\mathcal{B}_{\mathrm{geo}}$, let $\Delta_{\mathrm{nuis}}(\pi_a,\pi_b)$ collect all pairwise nuisance gaps, and let $\varepsilon$ collect their declared tolerances. Searching the lower and upper context tails, the selected low- and high-context splits solve
\begin{equation}
\begin{aligned}
(\pi_L,\pi_H)
&=
\arg\max_{\pi_a\neq\pi_b\in\mathcal{B}_{\mathrm{geo}}}
\log
\frac{D_{\mathrm{ctx}}(\pi_b)}
     {D_{\mathrm{ctx}}(\pi_a)}
\\
\mathrm{s.t.}\quad
&\log D_{\mathrm{ctx}}(\pi_a)\leq q_{.20},\;\;
\log D_{\mathrm{ctx}}(\pi_b)\geq q_{.80},\\
&\Delta_{\mathrm{nuis}}(\pi_a,\pi_b)
\preceq\varepsilon .
\end{aligned}
\label{eq:profile-match}
\end{equation}
The resulting continuous context ratio is $R_{\mathrm{ctx}}=D_{\mathrm{ctx}}(\pi_H)/D_{\mathrm{ctx}}(\pi_L)$. All quantities used in pair selection are computed without outcomes, predictions, or model scores. We report $R_{\mathrm{ctx}}\geq 3$ only as a post-selection benchmark; it plays no role in candidate construction, matching, or pair selection, and every selected pair enters primary evaluation.

The selected splits use distinct held-out masks while remaining matched on all measured nuisance dimensions, and are frozen before outcomes, predictions, or model rankings are accessed. Fixed-pair relabeling permutes node positions on the fixed graph while keeping each sample's feature--target pair $(x_i,y_i)$, fold assignment, and training procedure intact, so predictions from raw-$X$ models remain unchanged and only node--graph alignment varies. To trace how the contrast decays as this alignment weakens, we also permute an increasing fraction (relabeling dose, 0--100\%) of covariates across nodes sharing the same $(\pi_L,\pi_H)$ fold pair, progressively disrupting node--graph alignment while keeping fold membership and cross-fold contact intact.

A fixed-bank reselection control tests whether pair maximization alone can produce large contrasts under random covariate alignment. Holding $\mathcal{B}_{\mathrm{geo}}$ fixed, each covariate relabeling recomputes $D_{\mathrm{ctx}}$ and reruns tail-restricted strict matching and ratio maximization (falling back to all strict matches in $\mathcal{B}_{\mathrm{geo}}$ if no tail match exists), with independent RFF maps scoring the chosen pair. Because $\mathcal{B}_{\mathrm{geo}}$ is not rebuilt under each relabeling, this control tests pair selection within a fixed candidate pool rather than full bank regeneration.

Finally, we remeasure both the candidate banks and the frozen pairs under two alternative propagation operators: two-step symmetric-normalized GCN propagation \citep{kipf2017gcn} and a two-step personalized PageRank \citep{klicpera2019appnp} recurrence with continuation probability $.85$. Comparing candidate-rank agreement and frozen low/high ordering tests whether the contrast depends on the observed node--graph alignment rather than the specific lazy-random-walk operator. Complete tolerances, relabeling procedures, and alternative-operator definitions appear in the Supplementary Material.

\section{Experimental Design}
\label{sec:experiments}

\subsection{Datasets and Models}
\begin{table*}[t]
\centering
{%
\small
\setlength{\tabcolsep}{4pt}
\begin{tabularx}{\textwidth}{
@{}
l
>{\raggedright\arraybackslash}X
r
r
r
>{\raggedright\arraybackslash}p{0.19\textwidth}
r
@{}
}
\toprule
Dataset & Target & $N$ & $|E|$ & $d$ & Graph construction & Moran's $I$ \\
\midrule

London
& anxiety prescriptions per capita
& 4,994
& 29,472
& 155
& polygon adjacency
& .761 \\

Boston
& median home value
& 506
& 4,962
& 13
& coordinate 8-NN
& .529 \\

India
& poverty headcount ratio
& 521
& 4,888
& 10
& coordinate 8-NN
& .640 \\

NatRegimes
& 1990 county homicide rate
& 3,085
& 18,168
& 13
& polygon adjacency
& .388 \\

\bottomrule
\end{tabularx}
}
\caption{Datasets used for known-graph node regression. Edge counts follow the directed edge-index representation used by the models. Moran's $I$ describes spatial autocorrelation in the target and is not used in split construction.}
\label{tab:datasets}
\end{table*}

We evaluate on four node-regression datasets spanning public health \citep{zhao2026ustgnn}, housing, poverty, and crime, varying in graph size, feature dimension, and spatial construction (\cref{tab:datasets}). To sample both bank-construction and model-training variability within a tractable nested-evaluation budget, we use five independently constructed candidate banks per dataset and three model seeds within each bank. A second set of five disjoint banks for Boston and India assesses replication on newly generated splits.

Models are organized by the graph information available at prediction time. RF, XGB, and MLP use either raw covariates $X$ or graph-augmented features $[X,\mathbf{P}X,\mathbf{P}^{2}X]$. End-to-end message-passing models include GCN, GATv2, GraphSAGE, APPNP, GIN, and GCNII \citep{kipf2017gcn,brody2022gatv2,hamilton2017sage,klicpera2019appnp,xu2019gin,chen2020gcnii}. Because bank construction is label- and model-free, all split pairs are frozen before fitting any learner. A four-model core panel (raw-$X$ RF, raw-$X$ XGB, GCN, and GATv2) anchors our relabeling controls and unselected-split analyses, while the full twelve-model suite examines how sensitivity varies across architectures and graph-input access. Architectures, hyperparameter ranges, and training details appear in the Supplementary Material.

\subsection{Evaluation and Analysis}
The split constructor uses $K=5$ folds, two propagation steps, $\alpha=.5$, and 256 random Fourier features. All 20 matched pairs across the four datasets and five bank seeds enter the primary downstream evaluation, without excluding pairs below the post-selection $3\times$ benchmark. When testing replication on the five new candidate banks in Boston and India, we require $R_{\mathrm{ctx}}\geq 3$ for a bank seed to qualify and at least three qualifying seeds of five for dataset-level replication.

Predictions from the five held-out folds are concatenated before computing pooled out-of-fold RMSE, MAE, and $R^2$. To filter out near-ties, we track margin-aware winner changes: runs where $\pi_L$ and $\pi_H$ select different top models and the winner's RMSE lead exceeds 1\% or 3\% (relative to the best RMSE on the higher-error split). Statistical resampling preserves the nesting of model seeds within bank seeds, with Holm adjustment applied within each test family \citep{Holm1979ASS}.

Downstream evaluation proceeds in four steps: (1) primary comparisons across the 20 frozen pairs ($5\text{ banks}\times 3\text{ training seeds}=15$ runs per dataset), (2) mechanism checks via covariate relabeling and synthetic outcomes, (3) replication on newly generated banks, and (4) risk and target-weighted model selection across randomly sampled feasible splits. Full generator definitions, estimators, randomization procedures, and sensitivity analyses appear in the Supplementary Material.

\section{Results}
\label{sec:results}

We first test the graph-context contrast and its alignment dependence, then evaluate predictive risk and model selection.

\subsection{Strictly Matched Splits Exhibit Large Graph-Context Contrasts}

\begin{figure}[t]
\centering
\includegraphics[width=\columnwidth]{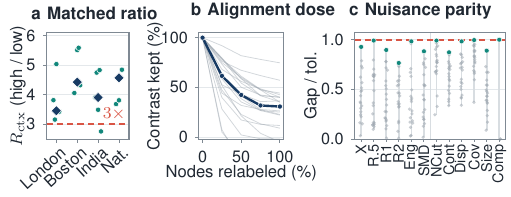}
\caption{Structural identification of graph-context contrasts. (a) Selected-pair $R_{\mathrm{ctx}}$ across five candidate banks per dataset; diamonds show medians and the dashed line marks the post-selection $3\times$ benchmark. One NatRegimes value at $9.204\times$ is clipped but retained in all summaries. (b) Pair-level log-context contrast retained under progressive within-stratum relabeling. (c) Nuisance gaps relative to matching tolerances; values at or below one satisfy strict matching.}
\label{fig:gcp-structural}
\end{figure}

\begin{figure}[t]
\centering
\includegraphics[width=\columnwidth]{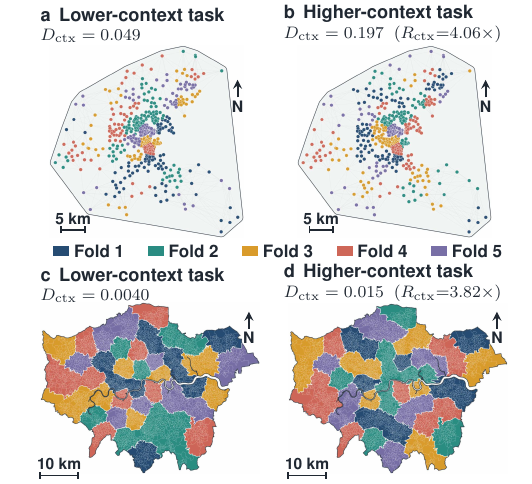}
\caption{Representative low/high-context fold assignments under strict nuisance matching for Boston (a,b) and London (c,d). Colors denote folds ($D_{\mathrm{ctx}}$ compared within dataset).}
\label{fig:gcp-pair-examples}
\end{figure}

Strict nuisance matching succeeds for all 20 dataset--bank combinations while preserving substantial separation in graph-context discrepancy. The pooled median $R_{\mathrm{ctx}}$ is $4.189\times$, with 19 of the 20 ratios exceeding the post-selection $3\times$ benchmark and one NatRegimes pair reaching $9.204\times$ (\cref{fig:gcp-structural}a). Meanwhile, every selected pair remains within the declared tolerances for raw-covariate discrepancy, fold geometry, train--test contact, coverage, fold size, component count, and relabeled-context discrepancy (\cref{fig:gcp-structural}c). Splits matched on these measured nuisance dimensions can therefore still differ substantially in graph-context discrepancy; the representative Boston and London pairs in \cref{fig:gcp-pair-examples} illustrate roughly fourfold contrasts.

The separation is robust across propagation operators. Candidate rankings under two-step symmetric-normalized GCN and personalized PageRank propagation remain strongly correlated with those under the primary lazy-random-walk operator, with median Spearman correlations of $.881$--$.978$. Across the 20 frozen pairs and two alternative operators, all 40 evaluations preserve $D_{\mathrm{ctx}}^{\mathrm{high}}>D_{\mathrm{ctx}}^{\mathrm{low}}$. Propagation choice affects the magnitude of the measured contrast but not its low/high ordering.

\subsection{The Contrast Depends on the Observed Node--Graph Alignment}
Progressive within-stratum relabeling markedly attenuates the frozen-pair contrast while leaving fold membership, geometry, and graph contact unchanged. At relabeling doses of 0, 25, 50, 75, and 100\%, the pooled median $R_{\mathrm{ctx}}$ drops steadily from $4.189\times$ to $2.594\times$, $2.006\times$, $1.637\times$, and $1.612\times$ (\cref{fig:gcp-structural}b). Full within-stratum relabeling removes a median 69.3\% of pair-level log separation, with negative $\log R_{\mathrm{ctx}}$ slopes in all 20 pairs (mean $-1.042$, 95\% CI $[-1.188,-.896]$); permuting covariates across the whole graph without fold-stratum constraints brings $R_{\mathrm{ctx}}$ close to one ($.985$--$1.198$; \cref{tab:confirmatory-summary}). Both results tie the contrast to observed covariate placement on the graph rather than holdout geometry alone.

In the fixed-bank reselection control (99 random covariate permutations per bank), the 20\%/80\% tail search finds no strict match at all, and even maximizing $R_{\mathrm{ctx}}$ over all strict matches in each bank never reaches the observed contrast in any of the 20 banks ($p=1/100=.01$). Reselection within a fixed bank therefore cannot reproduce the observed separation after relabeling, though it conditions on the existing banks rather than rebuilding them from scratch.

\begin{table*}[t]
\centering
\setlength{\tabcolsep}{3pt}
\begin{tabular*}{\textwidth}{@{\extracolsep{\fill}}lccccc@{}}
\toprule
Dataset &
\shortstack{Frozen-pair $R_{\mathrm{ctx}}$\\obs./relab.} &
\shortstack{Core 1\% change\\obs./relab.} &
\shortstack{Twelve-model\\$\geq1\%$} &
\shortstack{Twelve-model\\$\geq3\%$} &
\shortstack{Unselected splits\\partial $r$ (Holm)} \\
\midrule
London & $3.459/1.004$ & $6.7/0.0\%$ & $0.0\%$ & $0.0\%$ & $[-.141,-.000]\;(0/4)$ \\
Boston & $4.425/1.103$ & $6.7/6.7\%$ & $33.3\%$ & $0.0\%$ & $[.294,.347]\;(2/4)$ \\
India & $3.904/1.198$ & $46.7/0.0\%$ & $40.0\%$ & $20.0\%$ & $[.093,.268]\;(0/4)$ \\
NatRegimes & $4.571/.985$ & $0.0/0.0\%$ & $0.0\%$ & $0.0\%$ & $[-.023,-.002]\;(0/4)$ \\
\bottomrule
\end{tabular*}
\caption{Evidence across datasets. Columns report observed/relabeled context ratios, core-model 1\%-margin winner changes, twelve-model margin-aware winner changes, and nuisance-adjusted partial context--RMSE correlations across unselected splits. Parentheses give the number of Holm-significant models out of four.}
\label{tab:confirmatory-summary}
\end{table*}
\subsection{Predictive Effects Are Task- and Model-Dependent}

To test when structural separation translates into validation error, we first construct synthetic targets with controlled weight on neighborhood context orthogonal to raw features $X$. Raising this weight widens the high-minus-low RMSE gap on the observed graph across all four datasets (monotonically in 16 of 20 banks), whereas permuting node--graph alignment removes this trend and providing explicit neighborhood features $[X,C]$ to the learner weakens it. Context discrepancy therefore alters validation risk precisely when outcomes depend on neighborhood signal beyond raw covariates.

\begin{figure}[t]
\centering
\includegraphics[width=\columnwidth]{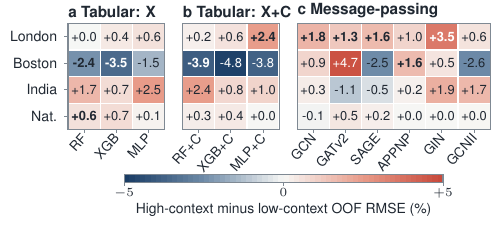}
\caption{Model responses to matched low- and high-context splits. Cells report the mean high-minus-low change in out-of-fold RMSE (\%) across five bank seeds and three model seeds; bold values have unadjusted bank-seed bootstrap intervals excluding zero; multiplicity-adjusted inference is reported in the Supplementary Material.}
\label{fig:model-family-response}
\end{figure}

On the real targets, leading models achieve out-of-fold $R^2$ values of $.49$--$.78$ (Supplementary Material), yet split sensitivity remains conditional. Across the 15 runs per dataset in the 12-model suite, 1\%-margin winner changes occur in 33.3\% of Boston and 40.0\% of India runs, reaching 20.0\% at a 3\% margin in India while absent in London and NatRegimes (\cref{tab:confirmatory-summary}). High context discrepancy does not make a split uniformly harder for every learner (\cref{fig:model-family-response}): in Boston, tabular models achieve lower RMSE on $\pi_H$ than on $\pi_L$ ($-1.5\%$ to $-4.8\%$), whereas message-passing models shift by $-2.6\%$ to $+4.7\%$, causing cross-family ranking flips. Even given identical multi-hop inputs $[X,\mathbf{P}X,\mathbf{P}^{2}X]$, end-to-end GNNs respond differently from lag-augmented MLPs. Nor does strong target spatial autocorrelation (Moran's $I$) imply ranking instability: London has the highest Moran's $I$ ($.761$), yet neighborhood lags reduce XGB error almost identically on $\pi_L$ and $\pi_H$ ($4.8\%$ vs.\ $4.6\%$), leaving rankings intact.

Permuting node--graph alignment also removes the ranking flips observed on the real targets: in India's four-model panel, the 1\%-margin flip rate drops from 46.7\% on the observed graph to 0\% under each of three random alignments. On the five newly generated replication banks, Boston meets the $R_{\mathrm{ctx}}\geq 3$ criterion in all five banks and reproduces this drop after relabeling (from 40.0\% to 13.3\% at a 1\% margin, and from 6.7\% to 0\% at 3\%). India reaches $R_{\mathrm{ctx}}\geq 3$ in only two of five new banks, below our three-bank threshold for dataset-level replication.

\begin{figure}[t]
\centering
\includegraphics[width=\linewidth]{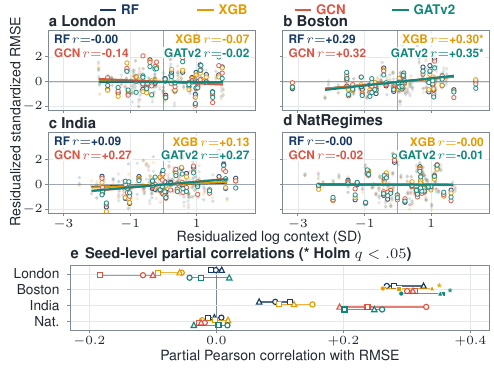}
\caption{Context--risk relationships across randomly sampled feasible splits. (a--d) Residualized log context and standardized RMSE after conditioning on patch count and nuisance descriptors. (e) Seed-level partial correlations; asterisks denote Holm-significant cells. Boston shows a significant positive gradient, India a positive but inconclusive trend after Holm adjustment, and London and NatRegimes near-null slopes.}
\label{fig:gcp-context-risk}
\end{figure}

These patterns are not limited to extreme low/high pairs. Across randomly sampled feasible splits, nuisance-adjusted $Q_{90}/Q_{10}$ context ratios still span $4.64\times$ to $10.32\times$. Boston exhibits positive context--RMSE partial correlations for all four core models ($r=.294$--$.347$, with XGB and GATv2 surviving Holm correction), India trends positive without passing multiplicity correction, and London and NatRegimes remain near zero (\cref{fig:gcp-context-risk,tab:confirmatory-summary}). Consequently, when weighting candidate splits to select a model for an unlabeled target region, adding $D_{\mathrm{ctx}}$ to geometry and raw descriptors lowers Boston selection regret by 12.4\% ($.0362$ to $.0317$) and raises top-1 accuracy from 57.4\% to 61.9\%, whereas India shows no comparable gain. Graph-context variation is therefore widespread across feasible splits, while its predictive and decision value depends on the task.

\subsection{Robustness and Boundary Conditions}

Large context contrasts persist under tighter or looser matching tolerances and alternative geometry-feasible bank definitions, although stringent geometry/contact bounds reduce pair availability. Moreover, all 40 selected splits fall within the normal raw-MMD range (below $Q_{90}$) of random reference splits, confirming that pairwise matching does not simply pair two high-shift outliers (full sensitivity curves appear in the Supplementary Material).

Matching ablations confirm that all three nuisance groups are needed. Maximizing context ratio under geometry-only or raw-only matching violates the omitted constraints in all 20 banks. Joint geometry-and-raw matching yields a median $R_{\mathrm{ctx}}$ of $4.315\times$ but satisfies relabeled-context parity in only 16 of 20 banks; \gcpcv retains a comparable $4.189\times$ contrast while meeting every nuisance constraint across all 20 banks.

The low/high ordering is likewise stable across 1,620 post-selection diffusion variants spanning $R\in\{128,256,512\}$, $\alpha\in\{.3,.5,.8\}$, and $L\in\{1,2,3\}$: every variant preserves $D_{\mathrm{ctx}}(\pi_H)>D_{\mathrm{ctx}}(\pi_L)$, and rebuilding candidate banks across $(\alpha,L)$ yields strict matches in all 36 settings (median rank correlation $.976$). Repeating the full construction at $K=7$ and $K=10$ produces strict matches in all 40 dataset--seed banks, exceeding $3\times$ in 20/20 and 19/20 banks.

\section{Discussion}
\label{sec:discussion}
Graph-context discrepancy is structurally distinct from conventional split descriptors, yet its predictive consequences are conditional. Geometry, fold size, graph contact, and raw-covariate balance describe where labels are withheld and how held-out nodes differ marginally, not which neighborhood covariates message passing aggregates. Nuisance matching, covariate relabeling, and alternative propagation operators establish alignment-specific separation across all four graphs, whereas model-selection shifts emerge in Boston and India rather than London or NatRegimes.

In practice, deployment requirements first define the spatial-validation class, after which \gcpcv supports two outcome-blind protocols. Without a specific deployment target, practitioners can evaluate both frozen splits and retain model-ranking claims only when they agree: in the 12-model suite, $\pi_L$ and $\pi_H$ pick different winners in 10/15 Boston and 10/15 India runs, and deploying one split's winner on the other split incurs over 3\% extra RMSE in more than half of runs (up to 15.2\%). When an unlabeled deployment region is observed, practitioners can check that its descriptors (including $D_{\mathrm{ctx}}$) fall within the candidate bank and reweight splits toward that target \citep{brenning2026targetweighted}, as in Boston where context weighting shifts a representative target choice from XGB to the true optimum RF. Here we focus on fixed spatial graphs with observed features (with an external fifth city and a batch-inductive test in the Supplementary Material); extending context profiling to dynamic, learned, or nonspatial graphs is a natural next step.

\section{Related Work}
\label{sec:related}

\paragraph{Spatial validation and deployment shift.} Spatial block and buffer protocols reduce train--test dependence under geographic separation \citep{roberts2017cross,valavi2019blockcv,ploton2020spatial}. Distance-matched methods align validation with target prediction distances \citep{mila2022nearest,linnenbrink2024knndm}, while deployment-oriented methods assess target support or reweight folds via observable descriptors \citep{Meyer2020PredictingIU,brenning2026targetweighted}. Whereas those methods choose or weight a spatial validation strategy, \gcpcv profiles how graph-context discrepancy still varies among splits that all satisfy the same spatial design.

\paragraph{Evaluation under graph shift.}
Graph benchmark studies emphasize reproducible protocols and shared splits \citep{hu2020ogb,shchur2018pitfalls,errica2020fair}, while graph OOD work constructs cross-environment shifts or invariant training \citep{gui2022good,wu2022eerm} and shift-robust GNNs reweight localized labels during fitting \citep{Zhu2021ShiftRobustGO}. Prior GNN analyses also link train--test aggregated-feature distance to subgroup fairness and structural disparity \citep{ma2021subgroup,mao2023demystifying} and examine label-position bias \citep{han2023towards}. Rather than diagnosing a trained GNN on one split, \gcpcv designs outcome-blind, nuisance-matched spatial fold pairs before model evaluation.

\paragraph{Distribution discrepancy and message passing.} Two-sample distances such as MMD quantify train--test shift \citep{gretton2012kernel,quinonero2009dataset}. Whereas marginal discrepancy captures raw-covariate imbalance, GNNs consume both raw and propagated neighborhood features \citep{kipf2017gcn,velickovic2018gat}. Context-only diffusion separates propagation-induced discrepancy from raw balance and provides a fixed label-free measure whose ordering holds across propagation operators.

\section{Conclusion}

A spatial-validation strategy does not uniquely determine the neighborhood information exposed to a GNN at held-out nodes. On a fixed known graph, fold assignments satisfying the same spatial constraints can still induce substantially different train--test graph-context discrepancy. \gcpcv profiles this residual variation within a controlled distributed multi-block setting, selects a strictly nuisance-matched low/high-context pair, and freezes them before predictive evaluation. Covariate relabeling and alternative propagation operators confirm that the contrast depends on the observed covariate--graph alignment, while downstream experiments show that its effects on risk and model selection depend on the graph, outcome, and learner. Known-graph evaluation should therefore profile graph-context discrepancy alongside geometry, graph contact, and raw-covariate shift.

\section*{Acknowledgments}
We would like to thank the members of the HKUST(GZ) Urban Morphology Studio for their discussions. This work was supported by the Guangdong Basic and Applied Basic Research Foundation (202511515110224).

\bibliography{references}

\clearpage
\appendix
\setcounter{figure}{0}
\renewcommand{\thefigure}{S\arabic{figure}}
\setcounter{table}{0}
\renewcommand{\thetable}{S\arabic{table}}
\setcounter{equation}{0}
\renewcommand{\theequation}{S\arabic{equation}}
\setcounter{algorithm}{0}
\renewcommand{\thealgorithm}{S\arabic{algorithm}}
\setcounter{proposition}{0}

\twocolumn[
\begin{center}
{\LARGE\bf Supplementary Material:\\[4pt]
Beyond Holdout Geometry: Graph-Context Profiling for Spatial GNN Validation\par}
\vspace{1.5em}
\end{center}
]

\section{Supplementary Overview}
\label{sec:scope}
\renewcommand{\topfraction}{0.90}
\renewcommand{\bottomfraction}{0.85}
\renewcommand{\textfraction}{0.08}
\renewcommand{\floatpagefraction}{0.75}
\renewcommand{\dbltopfraction}{0.90}
\renewcommand{\dblfloatpagefraction}{0.75}

This supplement provides the complete specification and evidence for the main
paper's two-level thesis: graph context is structurally non-redundant with
respect to conventional split descriptors, while its predictive consequences
are conditional. The evidence follows three steps. Nuisance-matched tasks
establish the residual structural contrast; fixed-graph covariate relabeling,
within-bank reselection, and alternative propagation witnesses identify its
alignment-specific structural content; and downstream analyses locate the
graph--outcome--model settings in which it affects risk or ranking. The
sections below define the geometry-feasible candidate bank, context-only
witness, pairwise matching rules, and outcome-blind evaluation protocol before reporting
structural robustness, predictive analyses, deployment-mask results, and the
boundary conditions observed across the four study graphs.

\begin{table}[!htb]
\centering
\scriptsize
\setlength{\tabcolsep}{3.5pt}
\begin{tabular}{p{.28\columnwidth}p{.62\columnwidth}}
\toprule
Main-paper claim & Supplementary evidence \\
\midrule
Structural non-redundancy & Bank definition, matching-policy and representation ablations, construction-time $(\alpha,L)$ sensitivity, runtime cost, and absolute raw-shift bounds \\
Alignment specificity & Fixed-bank selection-aware relabeling, contact-stratified dose decay, and stability across propagation witnesses \\
Predictive conditionality & Between-split risk envelope, full 12-model absolute RMSE/MAE/$R^2$, matched-lag controls, deployment decision value, and external/inductive evaluations \\
\bottomrule
\end{tabular}
\caption{Relationship between the main-paper claims and the supporting material reported here.}
\label{tab:supp-roadmap}
\end{table}

\section{Method Details}
\label{supp:sec:method}

\paragraph{Deployment setting.}
The primary setting is transductive node regression on a fixed spatial neighborhood graph.
Graph topology, node coordinates, and node covariates are observed at
prediction time, while outcomes are withheld across multiple locally compact patches. The
design first profiles whether conventional split descriptors determine
graph-context discrepancy, then evaluates whether the residual contrast alters
validation risk or model ranking. All candidate banks and matched split pairs are constructed solely from unlabeled graph topology, coordinates, and covariates prior to model fitting.

\paragraph{Geometry-feasible candidate bank.}
Coordinates are normalized independently along each spatial axis before
micro-block construction. For each $\gamma\in\{5,7,10\}$, the domain is divided
into $K\gamma$ micro-blocks; a resolution is rejected if any micro-block has
diameter above $.40$. Each candidate fold must satisfy the calibrated aggregate
NCut/contact interval, at least $.15$ normalized bounding-box coverage, at least
$.30$ mean pairwise dispersion among selected micro-block centroids, at least
two connected components in the induced micro-block adjacency graph, and a
node-count deviation of at most 25\% from $1/K$. These conditions define the
geometry-feasible bank. Initial balanced partitions are adjusted to satisfy these spatial bounds, and search proposals use raw-balance tie-breaking and context-guided local swaps to diversify candidates without imposing an absolute
raw-discrepancy cutoff on bank admission.

For two candidate tasks $a$ and $b$, define the relative gap
\begin{equation}
\Delta(u_a,u_b)=
\frac{|u_a-u_b|}
{\max\{(|u_a|+|u_b|)/2,10^{-12}\}}.
\label{eq:relative-gap}
\end{equation}
\paragraph{Strict pairwise nuisance matching.}
Every selected low/high pair obeys relative gaps of at most $.10$ for full-feature
linear MMD, RBF-RFF MMD at bandwidth multipliers $.5$, $1$, and $2$, sampled
energy distance, fold-wise NCut, fold-wise contact, and fold-wise dispersion.
The maximum-feature SMD gap is at most $.05$; fold-wise coverage and fold-size
gaps are at most $.10$ and $.04$; sorted fold component counts may differ by
at most one; the relative relabeled-context gap is at most $.15$. Aggregate
geometry, contact, fold-size, and relabeled-context tolerances apply alongside these fold-wise
calipers. Sorting the fold-level descriptors removes dependence on
arbitrary fold IDs, and NCut is constrained to the distributed-local contact
interval rather than minimized. Only pairs satisfying all declared raw, geometric, contact, and relabeled-context calipers constitute strict nuisance matches within the
geometry-feasible bank.

For a fold $k$, fold NCut is its outgoing cut weight divided by the incident
volume of its selected micro-blocks, while fold contact is the same outgoing
cut weight divided by the total graph edge weight. Aggregate NCut sums the
one-versus-rest cut/volume values over folds. Aggregate contact is
$2/K$ times the fraction of graph edges whose endpoints receive different fold
labels. Coverage is the area of the fold's normalized centroid bounding box;
dispersion is the mean pairwise Euclidean distance among its selected
micro-block centroids; component count is measured on the subgraph induced by
those micro-blocks.

\paragraph{Context-only witness.}
Let $Z^{(0)}=X$ and
\[
Z^{(\ell)}=(1-\alpha)Z^{(\ell-1)}+\alpha D^{-1}AZ^{(\ell-1)},
\]
with $D_{ii}^{-1}=0$ for isolated zero-degree nodes so that $(1-\alpha)Z_i^{(\ell-1)}$ is retained. Diffusion increments are stacked as
$\psi_i^{(L)}=[Z_i^{(1)}-Z_i^{(0)}\mathbin{\|}\cdots\mathbin{\|}
Z_i^{(L)}-Z_i^{(L-1)}]$. This removes the raw $X$ coordinate already
controlled by raw MMD. The primary graph-context discrepancy is RBF MMD on
$\psi^{(L)}$, approximated by a fixed random Fourier feature (RFF) map. A
second map is computed after a fixed permutation of the node--graph alignment
and records context discrepancy under a relabeled alignment.
For a $K$-fold assignment, task-level graph-context discrepancy sums the one-versus-rest squared
fold discrepancies,
\begin{equation}
D_{\mathrm{ctx}}(\pi)=
\sum_{k=1}^{K}
D_{\mathrm{ctx}}(\mathcal S_k,\mathcal T_k).
\label{eq:supp-task-context}
\end{equation}
Within each fold, weighting micro-block feature means by node count exactly
recovers the node-level train and test means, and summing across folds leaves pairwise ratios $R_{\mathrm{ctx}}$ invariant to constant $1/K$ rescaling.

\paragraph{Task-bank search.}
For each dataset and bank seed, initial balanced micro-block assignments are
adjusted until all spatial feasibility constraints hold, after which feasible
micro-block swaps explore admissible splits via a deduplicated bounded beam
search targeting at least 1,000 candidates per resolution $\gamma$. Raw-balance
tie-breaking and context-guided local swaps explore both lower and higher
RFF-context regions while maintaining nuisance proximity. Every admitted
candidate records aggregate and fold-wise geometry, full-feature raw
diagnostics, observed graph-context discrepancy, and fixed-relabeling context
discrepancy.

\paragraph{Profile resolution.}
Pair selection searches the bottom and top 20\% of each bank and
retains only pairs satisfying every full-feature raw-diagnostic, fold-wise geometry,
aggregate, and relabeled-context caliper. Among strict nuisance matches across all three
micro-block resolutions, it selects the pair with the largest continuous
$R_{\mathrm{ctx}}=D_{\mathrm{ctx},H}/D_{\mathrm{ctx},L}$. The
$R_{\mathrm{ctx}}\geq3$ threshold serves solely as a post-selection summary
benchmark and plays no role in candidate feasibility, pairwise nuisance parity, or
pair maximization. Beyond this primary two-endpoint contrast, the profile-resolution diagnostic below also checks whether a single bank can simultaneously support five ordered quantiles
$q\in\{.1,.3,.5,.7,.9\}$ spanning at least a $3\times$ endpoint ratio.

\paragraph{Deployment-mask target matching.}
For a target deployment mask with observed geometry, raw, and context descriptors, two
weighting estimators are compared over the matched task bank. Both standardize
descriptors within dataset, retain the 20 nearest tasks in geometry/raw space,
and weight eight tasks by inverse distance. The baseline computes its
eight-neighbor distances from geometry and raw descriptors alone, whereas the context-conditioned
estimator includes the context-only RFF coordinate within the same 20-task
nuisance neighborhood (with a $.10$ distance floor to prevent single-task
dominance). Target support requires lying within the bank's context range
expanded by half an IQR and having nearest nuisance RMS distance at most three.
All weights and support checks depend solely on unlabeled descriptors prior to evaluating held-out predictions.

The comparison pools all 50 fold-level validation tasks (five bank seeds $\times$ two endpoints $\times$ five
folds) across 90 uniformly sampled geometry-feasible target
masks per dataset. Primary metrics are relative absolute RMSE-estimation error,
relative model-selection regret, and top-1 selection accuracy (5,000 mask-bootstrap replicates).

\begin{algorithm}[t]
\caption{\gcpcv candidate-bank construction and pair selection}
\label{alg:supp-gcp}
\begin{algorithmic}[1]
\REQUIRE known graph, covariates, coordinates, declared geometry
\STATE Compute fixed raw, true-context, and relabeled-context descriptors
\FOR{$\gamma\in\{5,7,10\}$}
\STATE Construct micro-blocks and reject diameter-infeasible resolutions
\STATE Generate at least 1,000 deduplicated geometry-feasible assignments
\STATE Record raw, geometry, true-context, and relabeled-context descriptors
\STATE Search distinct bottom/top-20\% assignments by $\log D_{\mathrm{ctx}}$
\STATE Retain pairs satisfying every strict pairwise nuisance caliper
\ENDFOR
\STATE Return the strict nuisance match with largest continuous $R_{\mathrm{ctx}}$
\STATE Record the post-selection $3\times$ summary benchmark separately
\STATE Freeze tasks before accessing outcomes or model scores
\STATE Evaluate observed- and fixed-graph relabeling controls
\end{algorithmic}
\end{algorithm}

\section{Proofs and Witness Interpretation}
\label{sec:proofs}

Let $\bar\psi_{\mathcal S}=|\mathcal S|^{-1}\sum_{i\in\mathcal S}\psi_i^{(L)}$
and $\bar\psi_{\mathcal T}=|\mathcal T|^{-1}\sum_{i\in\mathcal T}\psi_i^{(L)}$
denote the mean context-only exposure on training and test nodes, so
$D_{\mathrm{lin}}(\mathcal S,\mathcal T)=\|\bar\psi_{\mathcal S}-\bar\psi_{\mathcal T}\|_2^2$.

\begin{proposition}[Linear exposure witness]
\label{supp:prop:context-witness}
For any $g_w(i)=w^\top\psi_i^{(L)}$,
\begin{equation}
\left|\mathbb{E}_{\mathcal S}g_w-\mathbb{E}_{\mathcal T}g_w\right|
\leq \|w\|_2
\sqrt{D_{\mathrm{lin}}(\mathcal S,\mathcal T)}.
\end{equation}
\end{proposition}
\begin{proof}
The left side equals $|w^\top(\bar\psi_{\mathcal S}-\bar\psi_{\mathcal T})|$;
Cauchy--Schwarz gives the bound (tight when $w\propto\bar\psi_{\mathcal S}-\bar\psi_{\mathcal T}$).
\end{proof}

\begin{proposition}[Raw balance does not imply context balance]
\label{supp:prop:raw-graph-separation}
There exist a known graph, covariates, and a partition with zero raw linear
MMD and positive one-step context linear MMD.
\end{proposition}
\begin{proof}
Take four nodes with $x=(0,2,0,2)$, $\mathcal S=\{1,2\}$, $\mathcal T=\{3,4\}$, and undirected edges $(1,3),(2,3),(3,4)$ (degrees $(1,1,3,1)$). Both folds have empirical raw law $\frac{1}{2}\delta_0+\frac{1}{2}\delta_2$ and mean $1$, so raw MMD vanishes. One-step random-walk averages are $(0,0,4/3,0)$, giving lazy increments $\alpha(0,-2,4/3,-2)$ with means $-\alpha$ on $\mathcal S$ and $-\alpha/3$ on $\mathcal T$, difference $2\alpha/3$, and $D_{\mathrm{lin}}(\mathcal S,\mathcal T)=4\alpha^2/9>0$ for all $\alpha>0$.
\end{proof}

For empirical context laws $P_d^{C}=|d|^{-1}\sum_{i\in d}\delta_{\psi_i^{(L)}}$ ($d\in\{\mathcal S,\mathcal T\}$) and $h\in\mathcal H_k$,
\begin{equation}
\left|\mathbb{E}_{P_{\mathcal S}^{C}}h-\mathbb{E}_{P_{\mathcal T}^{C}}h\right|
\leq \|h\|_{\mathcal H_k}
\operatorname{MMD}_k\!\left(P_{\mathcal S}^{C},P_{\mathcal T}^{C}\right).
\end{equation}
For the RFF kernel $k_R(c,c')=\Phi_R(c)^\top\Phi_R(c')$, $\operatorname{MMD}_{k_R}(P_{\mathcal T}^{C},P_{\mathcal S}^{C})=\sqrt{D_{\mathrm{ctx}}(\mathcal S,\mathcal T)}$.

\begin{proposition}[Fixed-predictor risk sensitivity]
\label{prop:context-risk}
For fold $k$ and a fixed predictor $h_k$ on $(\mathcal G,X)$, let $\ell_k(i)$ denote its realized (or conditional expected given $(\mathcal G,X)$) node loss, so $R_d(h_k)=|d|^{-1}\sum_{i\in d}\ell_k(i)$ for $d\in\{\mathcal S_k,\mathcal T_k\}$. Let $\eta_{k,d}:\mathbb R^{Ld}\to\mathbb R$ satisfy $\eta_{k,d}(c)=\mathbb E_{I\sim\mathrm{Unif}(d)}[\ell_k(I)\mid \psi_I^{(L)}=c]$ on $\operatorname{supp}(P_d^{C})$, and set $\mathcal U_k=\operatorname{supp}(P_{\mathcal S_k}^{C})\cup\operatorname{supp}(P_{\mathcal T_k}^{C})$. If some $b_k\in\mathbb R$ and $f_k\in\mathcal H_{k_R}$ satisfy $\|f_k\|_{\mathcal H_{k_R}}\leq B_k$ and $\sup_{c\in\mathcal U_k}|\eta_{k,\mathcal S_k}(c)-b_k-f_k(c)|\leq\epsilon_k$, then with $\delta_k=\mathbb E_{P_{\mathcal T_k}^{C}}|\eta_{k,\mathcal T_k}(C)-\eta_{k,\mathcal S_k}(C)|$,
\begin{equation}
\begin{aligned}
\left|R_{\mathcal T_k}(h_k)-R_{\mathcal S_k}(h_k)\right|
&\leq B_k\,\operatorname{MMD}_{k_R}
\!\left(P_{\mathcal T_k}^{C},P_{\mathcal S_k}^{C}\right)\\
&\quad +2\epsilon_k+\delta_k.
\end{aligned}
\label{eq:fold-risk-bound}
\end{equation}
If $B=\max_k B_k$,
$\bar\epsilon=K^{-1}\sum_k\epsilon_k$, and
$\bar\delta=K^{-1}\sum_k\delta_k$, then
\begin{equation}
\frac{1}{K}\sum_{k=1}^{K}
\left|R_{\mathcal T_k}(h_k)-R_{\mathcal S_k}(h_k)\right|
\leq
B\sqrt{\frac{D_{\mathrm{ctx}}(\pi)}{K}}
+2\bar\epsilon+\bar\delta .
\label{eq:task-risk-bound}
\end{equation}
\end{proposition}
\begin{proof}
By the tower property, $R_d(h_k)=\mathbb E_{P_d^{C}}[\eta_{k,d}(C)]$. Adding and subtracting $\mathbb E_{P_{\mathcal T_k}^{C}}[\eta_{k,\mathcal S_k}(C)]$ bounds the conditional-mechanism gap by $\delta_k$. Replacing $\eta_{k,\mathcal S_k}$ by $b_k+f_k$ on $\mathcal U_k$ adds at most $\epsilon_k$ under each of $P_{\mathcal T_k}^{C}$ and $P_{\mathcal S_k}^{C}$; $b_k$ cancels across expectations, and the RKHS difference is at most $B_k\operatorname{MMD}_{k_R}(P_{\mathcal T_k}^{C},P_{\mathcal S_k}^{C})$, proving Equation~\eqref{eq:fold-risk-bound}. Using $\operatorname{MMD}_{k_R}=\sqrt{D_{\mathrm{ctx}}(\mathcal S_k,\mathcal T_k)}$, $B_k\leq B$, and Cauchy--Schwarz with Equation~\eqref{eq:supp-task-context} yields Equation~\eqref{eq:task-risk-bound}.
\end{proof}

The bound separates the measurable context-marginal term from RKHS
approximation and conditional-mechanism terms. Because it is an upper bound, it does not prescribe the sign or magnitude of a downstream error difference. Large structural
separation can therefore coexist with a weak predictive effect when the
conditional risk couples weakly to the witness. Lipschitz continuity
of the loss alone would instead yield a Wasserstein-type argument and is not
sufficient to replace the assumptions in Proposition~\ref{prop:context-risk}
with an RBF-MMD guarantee.

\paragraph{From within-task sensitivity to between-split comparison.}
For task $j\in\{L,H\}$, let $h_{jk}$ denote its fitted fold-$k$ predictor and
$w_{jk}=|\mathcal{T}_{jk}|/N$ ($\sum_{k=1}^{K}w_{jk}=1$). Applying Proposition~\ref{prop:context-risk} fold by fold,
define pooled out-of-fold risk $Q_j=\sum_{k=1}^{K}w_{jk}R_{\mathcal{T}_{jk}}(h_{jk})$,
fold-weighted training risk $A_j=\sum_{k=1}^{K}w_{jk}R_{\mathcal{S}_{jk}}(h_{jk})$, and
\[
U_j=\sum_{k=1}^{K}w_{jk}\!\left[
B_{jk}\,\operatorname{MMD}_{k_R}\!\left(P_{\mathcal{T}_{jk}}^{C},P_{\mathcal{S}_{jk}}^{C}\right)
+2\epsilon_{jk}+\delta_{jk}\right].
\]
Applying Equation~\eqref{eq:fold-risk-bound} fold by fold and the triangle
inequality yields
\begin{equation}
\begin{aligned}
\left|(Q_H-Q_L)-(A_H-A_L)\right|&\leq U_H+U_L,\\
\left|Q_H-Q_L\right|&\leq \left|A_H-A_L\right|+U_H+U_L.
\end{aligned}
\label{eq:between-split-bound}
\end{equation}
Predictors may differ across tasks because $|A_H-A_L|$ enters explicitly. With $B_j=\max_k B_{jk}$, Cauchy--Schwarz gives $U_j\leq B_j\|w_j\|_2\sqrt{D_{\mathrm{ctx}}(\pi_j)}+\sum_{k=1}^{K}w_{jk}(2\epsilon_{jk}+\delta_{jk})$, reducing to $B_j\sqrt{D_{\mathrm{ctx}}(\pi_j)/K}+2\bar\epsilon_j+\bar\delta_j$ for equal fold sizes ($\|w_j\|_2\leq 1.25/\sqrt{K}$ under $\pm25\%$ fold-size bounds). Under squared loss, $\sqrt{Q_j}$ is pooled OOF RMSE and
$|\sqrt{Q_H}-\sqrt{Q_L}|=|Q_H-Q_L|/(\sqrt{Q_H}+\sqrt{Q_L})$ whenever
$\sqrt{Q_H}+\sqrt{Q_L}>0$, providing a sensitivity envelope rather than a monotone guarantee.

\begin{figure}[!htb]
\centering
\includegraphics[width=\columnwidth]{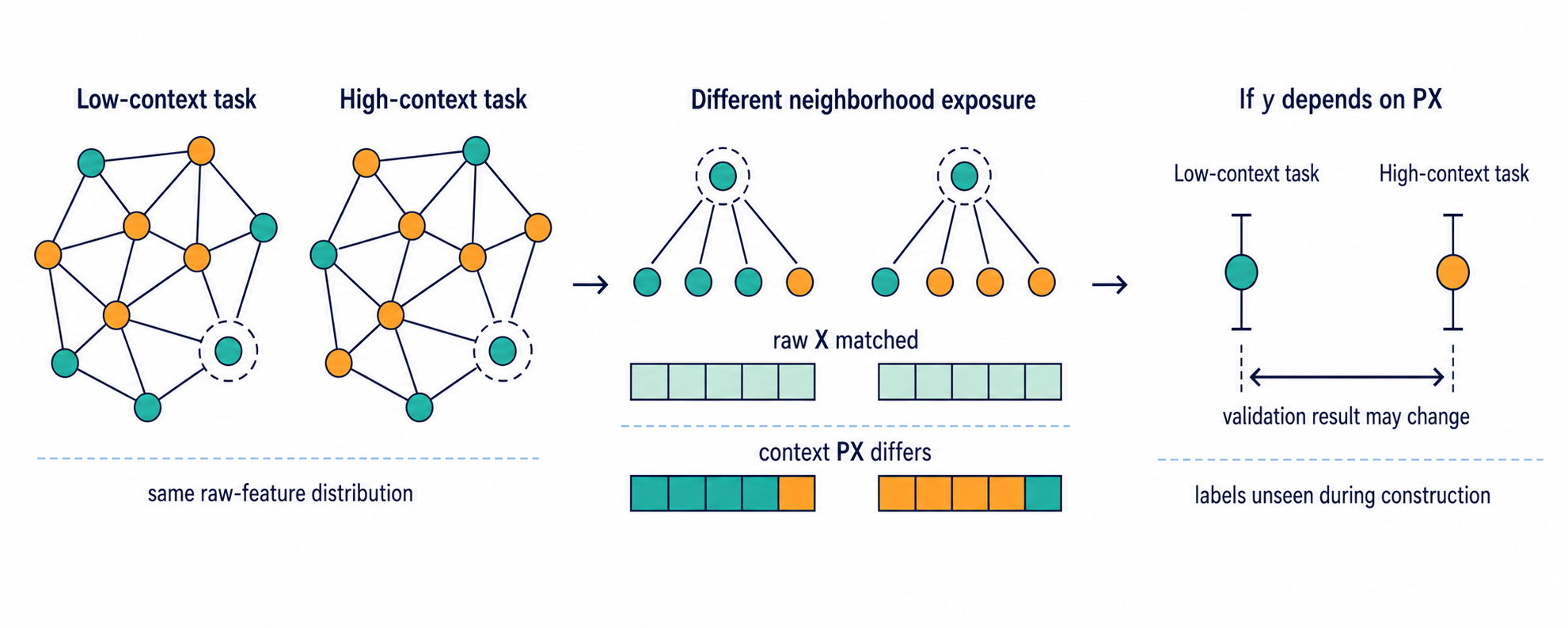}
\caption{Raw-feature balance does not determine graph-context exposure. Two tasks can match in their raw-feature distributions while assigning held-out nodes to graph positions with different one-hop covariate neighborhoods.}
\label{fig:synthetic-dgp}
\end{figure}

\section{Data and Statistical Protocol}
\label{sec:data}

\begin{figure}[!htb]
\centering
\includegraphics[width=\columnwidth]{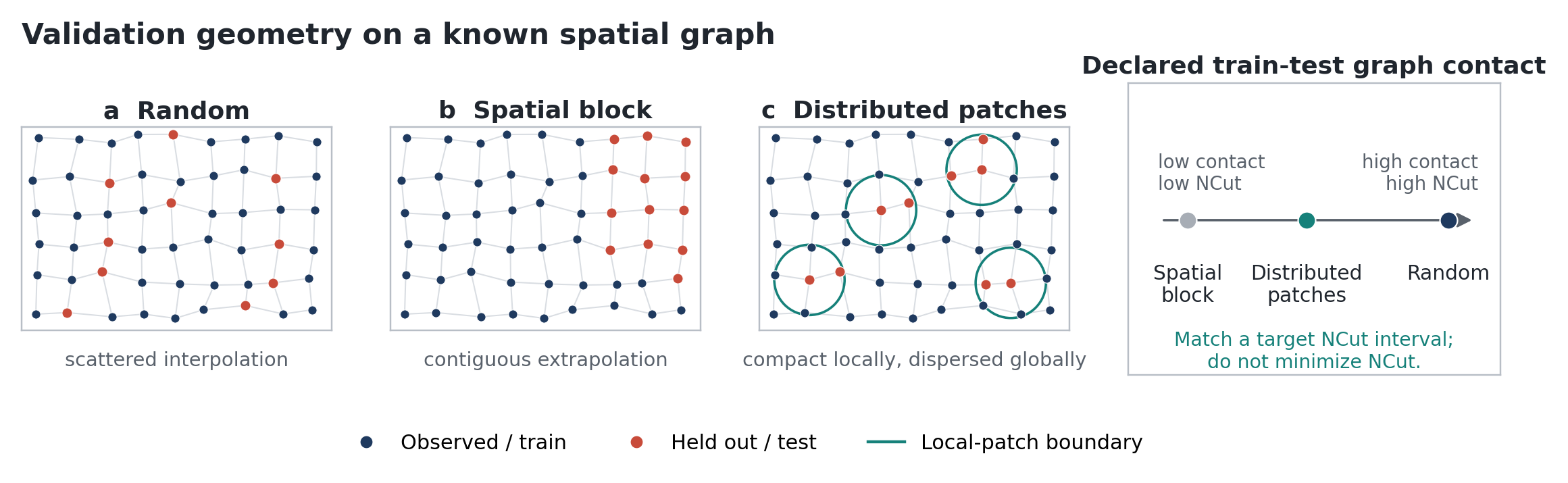}
\caption{Deployment geometries on a fixed spatial neighborhood graph. Random-node folds represent scattered interpolation, spatial blocks represent contiguous-region extrapolation, and distributed-local folds withhold compact patches across the observed domain. \gcpcv profiles graph context within the declared distributed-local regime.}
\label{fig:protocol-regimes}
\end{figure}

\begin{table*}[!tb]
\centering
\scriptsize
\setlength{\tabcolsep}{5pt}
\begin{tabular}{p{0.16\textwidth}p{0.28\textwidth}p{0.24\textwidth}p{0.22\textwidth}}
\toprule
Protocol & Test geometry & Controlled shift & Target use \\
\midrule
Random & scattered single nodes & none by design & label imputation \\
Spatial block & one/few contiguous regions & spatial separation & new-region extrapolation \\
\rawcv & distributed-local patches & contact + raw MMD & one raw-balanced task \\
\gcpcv & distributed-local patches & pairwise nuisance parity & continuous context sensitivity \\
\bottomrule
\end{tabular}
\caption{Deployment geometry and graph-context profiling play different roles. Geometry defines the prediction question; \gcpcv constructs and compares nuisance-matched tasks within the distributed-local regime.}
\label{tab:protocol-semantics}
\end{table*}

\begin{table*}[!tb]
\centering
\scriptsize
\setlength{\tabcolsep}{4pt}
\begin{tabular}{llrrrllr}
\toprule
Dataset & Target & $N$ & $|E|$ & $d$ & Spatial unit & Graph & Moran's $I$ \\
\midrule
London & anxiety prescriptions per capita & 4,994 & 29,472 & 155 & LSOA & polygon adjacency & .761 \\
Boston & median home value & 506 & 4,962 & 13 & census tract & coordinate 8-NN & .529 \\
India & poverty headcount ratio & 521 & 4,888 & 10 & district & coordinate 8-NN & .640 \\
NatRegimes & 1990 county homicide rate & 3,085 & 18,168 & 13 & county & polygon adjacency & .388 \\
\bottomrule
\end{tabular}
\caption{Dataset and graph details. Edge counts follow the directed edge-index
representation used by the models. Moran's $I$ describes the target and is
never used by the split constructor.}
\label{tab:data}
\end{table*}

In the public Boston GeoPackage release,
coordinates are already stored in projected planar units despite an EPSG:4326 metadata tag; the 8-NN graph and
all spatial partitions operate on these planar coordinates directly. India and NatRegimes are reprojected to local UTM
coordinates, while London uses EPSG:27700.

The core predictive panel contains RF, XGB, GCN, and GATv2. The twelve-model
suite adds RF, XGB, and MLP on raw $X$ and
$[X,\mathbf{P}X,\mathbf{P}^{2}X]$, together with GraphSAGE, APPNP, GIN, and GCNII. Five candidate-bank seeds
capture split-construction variability, with three nested model-training seeds per bank.
Hierarchical intervals resample task seeds and then model seeds; cellwise tests
are corrected jointly within each analysis family. Predictions from all
held-out folds are concatenated before computing pooled out-of-fold RMSE, MAE,
and $R^2$.

\section{Structural Non-Redundancy and Alignment Specificity}
\label{sec:structural}

\paragraph{Default continuous contrast.}
Conventional split descriptors do not determine graph-context exposure in the
primary task banks. The label-free constructor finds a nuisance-matched
pair in every one of the 20 candidate banks, and their continuous ratios
have a pooled median of 4.189 (Table~\ref{tab:strict-resolution}). Nineteen
ratios exceed the post-selection $3\times$ benchmark; India seed
4 has ratio 2.758. All 20 matches enter the primary four-model and twelve-model
summaries. The $3\times$ threshold applies only to analyses requiring a minimum context separation, including the disjoint-bank replication.

\begin{table}[!htb]
\centering
\scriptsize
\setlength{\tabcolsep}{3pt}
\begin{tabular}{lrrrr}
\toprule
Dataset & Matched pairs & Ratio $\geq3$ & Median ratio & Maximum \\
\midrule
London & 5/5 & 5/5 & 3.459 & 5.038 \\
Boston & 5/5 & 5/5 & 4.425 & 5.591 \\
India & 5/5 & 4/5 & 3.904 & 4.834 \\
NatRegimes & 5/5 & 5/5 & 4.571 & 9.204 \\
\bottomrule
\end{tabular}
\caption{Nuisance-matched contrasts under the context-only witness. Every pair passes the full-feature
raw-distribution, fold-wise geometry, aggregate, and relabeled-context conditions.}
\label{tab:strict-resolution}
\end{table}

\subsection{Matching-Policy Ablation}
\label{sec:matching-ablation}

The selected contrast is useful only when its competing explanations are held
comparable. The bottom/top-20\% continuous-ratio search is therefore repeated
within the same realized geometry-feasible banks while varying
the pairwise matching families. Geometry-only matching enforces fold geometry,
contact, size, and component parity. Raw-only matching enforces the linear,
multi-bandwidth RBF, energy, and feature-level raw diagnostics. Their union
forms the geometry+raw condition, while the complete policy additionally
matches fixed-relabeling context exposure.

\begin{figure*}[!tb]
\centering
\includegraphics[width=.92\linewidth]{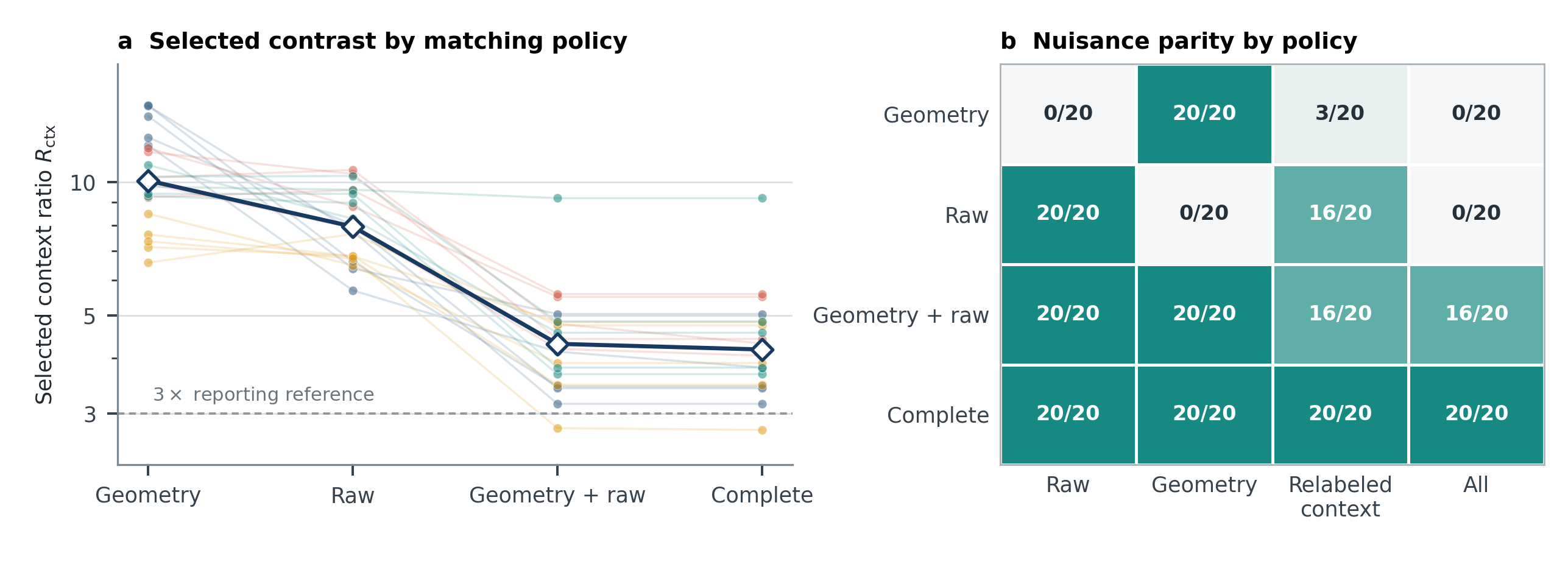}
\caption{Matching-policy ablation over the same 20 candidate banks.
(a) Continuous context ratios selected under each policy; thin lines connect
the same candidate bank and diamonds show pooled medians. Larger ratios
under weaker policies reflect uncontrolled nuisance differences rather than cleaner isolation. (b) Fraction of
selected pairs satisfying each nuisance constraint family. Geometry-only and
raw-only matching produce extreme but confounded contrasts, whereas the
complete policy satisfies every constraint family.}
\label{fig:matching-ablation}
\end{figure*}

\begin{table}[!htb]
\centering
\scriptsize
\setlength{\tabcolsep}{3.0pt}
\begin{tabular}{lrrrrr}
\toprule
Policy & Median ratio & Raw & Geometry & Relabeled & All \\
\midrule
Geometry only & 10.083 & 0 & 20 & 3 & 0 \\
Raw only & 7.938 & 20 & 0 & 16 & 0 \\
Geometry + raw & 4.315 & 20 & 20 & 16 & 16 \\
Complete GCP & 4.189 & 20 & 20 & 20 & 20 \\
\bottomrule
\end{tabular}
\caption{Matching-policy ablation. Columns count selected pairs satisfying
each nuisance constraint family across the 20 candidate banks. The ratio is the pooled
median of the continuous high/low context contrast.}
\label{tab:matching-ablation}
\end{table}

The partial policies produce larger apparent context ratios because they omit
constraints that limit alternative explanations. Geometry-only pairs violate
at least one raw-distribution tolerance in all 20 banks, with a median maximum
raw gap 7.03 times its tolerance. Raw-only pairs violate geometry or contact
parity in all 20 banks, with a median maximum gap 2.13 times its tolerance.
Geometry+raw matching already selects the complete-policy pair in 16 of 20 banks;
the remaining four selections exceed fixed-relabeling parity by 1.11--1.51 times
its tolerance. The complete policy therefore trades a modest amount of
separation to ensure that every selected pair satisfies all declared nuisance constraints.

\subsection{Bank Definition and Threshold Sensitivity}
\label{sec:threshold-sensitivity}

\paragraph{Sensitivity design.}
Alternative specifications test whether structural non-redundancy is tied
to a single tolerance choice. Pairwise-caliper and tail-width analyses rematch
the realized candidate banks, while hard-constraint rows filter those
banks under tighter spatial bounds before rematching (a conservative availability check because no additional candidates are generated for the tighter regime). Ratio-benchmark rows
simply recount how many of the 20 default continuous ratios exceed alternative post-selection thresholds. Tables
\ref{tab:pair-caliper-sensitivity} and \ref{tab:bank-hard-sensitivity} report
medians and interquartile ranges across matched banks.

\begin{table}[!htb]
\centering
\scriptsize
\setlength{\tabcolsep}{3.2pt}
\begin{tabular}{lrrrr}
\toprule
Specification & Match & Median & IQR & $\geq3$ \\
\midrule
Default & 20/20 & 4.189 & [3.636,4.837] & 19 \\
All calipers $\times.90$ & 17/20 & 3.489 & [3.173,3.999] & 14 \\
All calipers $\times.75$ & 6/20 & 2.726 & [2.316,3.335] & 2 \\
All calipers $\times1.10$ & 20/20 & 5.519 & [4.677,5.747] & 20 \\
Raw only $\times.75$ & 20/20 & 3.733 & [3.013,4.354] & 15 \\
Geometry/contact $\times.75$ & 12/20 & 3.041 & [2.441,3.305] & 6 \\
Relabeled context $\times.75$ & 20/20 & 3.981 & [3.451,4.837] & 18 \\
Exact component vectors & 14/20 & 2.962 & [2.569,3.338] & 7 \\
\bottomrule
\end{tabular}
\caption{Strict pairwise-caliper sensitivity. Multipliers scale the named
default continuous calipers; ``exact components'' replaces the one-component
gap with identical sorted component-count vectors. Ratios summarize successful
rematches.}
\label{tab:pair-caliper-sensitivity}
\end{table}

\begin{table}[!htb]
\centering
\scriptsize
\setlength{\tabcolsep}{3.2pt}
\begin{tabular}{lrrrr}
\toprule
Candidate-level definition & Match & Median & IQR & $\geq3$ \\
\midrule
Default & 20/20 & 4.189 & [3.636,4.837] & 19 \\
Coverage $\geq.18$ & 20/20 & 4.189 & [3.636,4.837] & 19 \\
Dispersion $\geq.35$ & 20/20 & 3.937 & [3.451,4.779] & 19 \\
Components $\geq3$ & 20/20 & 4.189 & [3.636,4.837] & 19 \\
Diameter $\leq.35$ & 20/20 & 4.189 & [3.636,4.837] & 19 \\
Fold balance $\pm20\%$ & 19/20 & 3.904 & [3.474,4.713] & 17 \\
NCut/contact Q15--Q85 & 18/20 & 4.331 & [3.814,4.813] & 18 \\
NCut/contact Q20--Q80 & 18/20 & 4.331 & [3.814,4.732] & 18 \\
Combined stricter setting & 16/20 & 3.937 & [3.482,4.765] & 15 \\
\bottomrule
\end{tabular}
\caption{Conservative sensitivity to the geometry-feasible bank definition.
Each row filters the default bank and then repeats strict pairwise
matching. The combined setting uses Q15--Q85, coverage $.18$, dispersion
$.35$, three components, diameter $.35$, and fold balance $\pm20\%$.}
\label{tab:bank-hard-sensitivity}
\end{table}

\begin{table*}[!tb]
\centering
\scriptsize
\setlength{\tabcolsep}{4pt}
\begin{tabular}{lrrrr}
\toprule
Specification & London & Boston & India & NatRegimes \\
\midrule
Default & 5/5; 3.459 & 5/5; 4.425 & 5/5; 3.904 & 5/5; 4.571 \\
All calipers $\times.90$ & 3/5; 3.426 & 5/5; 3.799 & 4/5; 3.697 & 5/5; 3.253 \\
All calipers $\times1.10$ & 5/5; 5.155 & 5/5; 5.708 & 5/5; 4.456 & 5/5; 5.831 \\
Raw only $\times.75$ & 5/5; 3.459 & 5/5; 4.425 & 5/5; 3.067 & 5/5; 3.782 \\
Geometry/contact $\times.75$ & 4/5; 2.831 & 3/5; 2.948 & 2/5; 2.711 & 3/5; 3.135 \\
Combined stricter setting & 4/5; 3.638 & 3/5; 4.057 & 4/5; 4.120 & 5/5; 4.341 \\
\bottomrule
\end{tabular}
\caption{Dataset-level availability and median continuous ratio under key
specifications. Each cell reports matched banks out of five followed by their median
ratio. Tightening geometry and contact calipers simultaneously represents the primary availability bottleneck.}
\label{tab:threshold-by-dataset}
\end{table*}

\begin{table}[!htb]
\centering
\scriptsize
\setlength{\tabcolsep}{4pt}
\begin{tabular}{lrrr}
\toprule
Setting & Count & Median & $\geq3$ \\
\midrule
Tail 10\% & 12/20 & 4.661 & 11 \\
Tail 15\% & 16/20 & 4.498 & 15 \\
Tail 20\% & 20/20 & 4.189 & 19 \\
Tail 25\% & 20/20 & 4.661 & 19 \\
Tail 30\% & 20/20 & 4.661 & 19 \\
\midrule
Benchmark $\geq2.0\times$ & 20/20 & 4.189 & -- \\
Benchmark $\geq2.5\times$ & 20/20 & 4.189 & -- \\
Benchmark $\geq3.0\times$ & 19/20 & 4.189 & -- \\
Benchmark $\geq3.5\times$ & 15/20 & 4.189 & -- \\
Benchmark $\geq4.0\times$ & 11/20 & 4.189 & -- \\
Benchmark $\geq5.0\times$ & 4/20 & 4.189 & -- \\
\bottomrule
\end{tabular}
\caption{Tail-width and ratio-benchmark sensitivity. Tail-width rows repeat pair matching under narrower or wider context quantiles, whereas ratio-benchmark rows recount how many of the 20 default pairs exceed each cutoff (leaving the pooled median at 4.189).}
\label{tab:resolution-sensitivity}
\end{table}

\paragraph{Absolute raw-shift envelope.}
Candidate feasibility does not impose an absolute raw budget; accordingly, the
40 selected endpoints are compared against the mean-fold PCA raw-MMD distribution of 90
independently generated deployment-like masks per dataset. Table~\ref{tab:raw-absolute-audit}
shows that every endpoint lies below the corresponding deployment Q90, 38/40 lie
below Q75, and 23/40 lie below the median. The comparison uses the same
PCA-based raw MMD evaluated during candidate search, alongside the stricter pairwise
linear, multi-bandwidth RBF, energy, and SMD calipers enforced during matching.

\begin{table}[!htb]
\centering
\scriptsize
\setlength{\tabcolsep}{3.4pt}
\begin{tabular}{lrrrrrr}
\toprule
& \multicolumn{2}{c}{Q50} & \multicolumn{2}{c}{Q75} & \multicolumn{2}{c}{Q90} \\
\cmidrule(lr){2-3}\cmidrule(lr){4-5}\cmidrule(lr){6-7}
Dataset & Value & Below & Value & Below & Value & Below \\
\midrule
London & .466 & 8/10 & .676 & 10/10 & .919 & 10/10 \\
Boston & .789 & 10/10 & .969 & 10/10 & 1.200 & 10/10 \\
India & .200 & 3/10 & .306 & 9/10 & .505 & 10/10 \\
NatRegimes & .183 & 2/10 & .305 & 9/10 & .456 & 10/10 \\
\bottomrule
\end{tabular}
\caption{Absolute raw-shift envelope. Quantiles are computed from 90 independent
deployment-like masks; entries report selected endpoints below each quantile
out of ten.}
\label{tab:raw-absolute-audit}
\end{table}

\paragraph{Alignment specificity for fixed pairs.}
Relabeling node covariates over the fixed graph substantially weakens the
contrast, tying it to the observed node--graph alignment. For each
nuisance-matched pair, 50 relabelings preserve the folds and covariate multiset
while changing their correspondence with graph positions.
Table~\ref{tab:strict-shuffle} reports the observed and relabeled ratios. The
observed value exceeds all 50 null values in every candidate bank, yielding
the smallest attainable permutation value $p=1/51=.0196$ across all 20 pairs.

\begin{table}[!htb]
\centering
\scriptsize
\setlength{\tabcolsep}{4pt}
\begin{tabular}{lrrr}
\toprule
Dataset & Observed & Relabeled & Significant seeds \\
\midrule
London & 3.459 & 1.004 & 5/5 \\
Boston & 4.425 & 1.103 & 5/5 \\
India & 3.904 & 1.198 & 5/5 \\
NatRegimes & 4.571 & .985 & 5/5 \\
\bottomrule
\end{tabular}
\caption{Strict-pair structural randomization. Ratios are medians over five
bank seeds, with 50 fixed relabelings per pair.}
\label{tab:strict-shuffle}
\end{table}

\subsection{Fixed-Bank Selection-Aware Relabeling}

The fixed-bank, selection-aware relabeling/reselection test asks whether the
observed alignment produces a larger context contrast than the same selection
rule can recover after covariates are relabeled over the fixed graph. The
primary candidate assignments, fold geometry, and precomputed nuisance
descriptors remain fixed. For each of $B=99$ relabelings per candidate
bank, the test recomputes candidate context scores, assigns low/high ranks,
reapplies strict nuisance matching, and maximizes the continuous context ratio
across the realized banks. Selection uses a fixed 256-feature RFF map, while
the reported ratio is the median over three disjoint 1,024-feature maps.

The bottom/top-20\% search produces no strict null pair across the 1,980
relabeling replicates. A conservative fallback therefore maximizes over
all strict nuisance matches in the bank, returning a feasible pair in all 1,980 searches. For $T=|\log R_{\mathrm{ctx}}|$, the bank-level Monte Carlo value is
\[
p=\frac{1+\sum_{b=1}^{B}\mathbb{I}(T_b\geq T_{\mathrm{obs}})}{B+1}.
\]
All 20 observed statistics exceed the maximum of their 99 null statistics,
attaining the finite-permutation resolution $p=.01$
(Table~\ref{tab:selection-aware-null}). Dataset-level observed summaries report
the median across the five bank-level observed ratios. For each relabeling seed,
the null ratios are first aligned across the five bank seeds and summarized by
their median; the reported dataset-level null quantile is the 95th percentile
of these 99 aligned medians, yielding observed medians of 3.500--4.213 versus
null 95th percentiles of 1.221--1.372 across the four datasets.

\begin{table*}[!tb]
\centering
\scriptsize
\setlength{\tabcolsep}{3.4pt}
\begin{tabular}{lrrrrrr@{\hspace{18pt}}lrrrrrr}
\toprule
Dataset & Seed & Observed & Null med. & Null Q95 & $p$ & Valid &
Dataset & Seed & Observed & Null med. & Null Q95 & $p$ & Valid \\
\midrule
London & 0 & 3.885 & 1.185 & 1.226 & .01 & 99 & India & 0 & 3.500 & 1.335 & 1.493 & .01 & 99 \\
London & 1 & 3.146 & 1.163 & 1.278 & .01 & 99 & India & 1 & 4.780 & 1.288 & 1.396 & .01 & 99 \\
London & 2 & 4.717 & 1.233 & 1.309 & .01 & 99 & India & 2 & 3.473 & 1.294 & 1.387 & .01 & 99 \\
London & 3 & 3.987 & 1.222 & 1.290 & .01 & 99 & India & 3 & 4.232 & 1.300 & 1.438 & .01 & 99 \\
London & 4 & 3.631 & 1.228 & 1.298 & .01 & 99 & India & 4 & 2.860 & 1.309 & 1.411 & .01 & 99 \\
\midrule
Boston & 0 & 3.773 & 1.212 & 1.317 & .01 & 99 & NatRegimes & 0 & 3.300 & 1.160 & 1.297 & .01 & 99 \\
Boston & 1 & 3.622 & 1.253 & 1.334 & .01 & 99 & NatRegimes & 1 & 8.638 & 1.205 & 1.289 & .01 & 99 \\
Boston & 2 & 5.017 & 1.242 & 1.325 & .01 & 99 & NatRegimes & 2 & 3.422 & 1.157 & 1.231 & .01 & 99 \\
Boston & 3 & 5.094 & 1.222 & 1.315 & .01 & 99 & NatRegimes & 3 & 3.879 & 1.187 & 1.266 & .01 & 99 \\
Boston & 4 & 4.213 & 1.235 & 1.314 & .01 & 99 & NatRegimes & 4 & 4.723 & 1.150 & 1.203 & .01 & 99 \\
\bottomrule
\end{tabular}
\caption{Fixed-bank, selection-aware relabeling/reselection results. ``Observed''
is the held-out RFF context ratio for the frozen pair;
``Null'' and Q95 summarize 99 fallback ratios after context
scoring, ranking, strict matching, and maximization are repeated within the
realized candidate bank. Valid counts fallback reselection
replicates returning a strict match. Each $p$ is a bank-level finite-permutation
value rather than a pooled test.}
\label{tab:selection-aware-null}
\end{table*}

The test is conditional on the realized candidate banks: because bank generation
uses raw-balance tie-breaking and context-guided local swaps, the procedure isolates candidate ranking, nuisance matching, and
continuous-ratio maximization within the realized banks rather than regenerating banks under
each relabeling.

\paragraph{Fold-contact-preserving alignment dose.}
The full randomization establishes a null endpoint but does not show how
gradually the strict contrast decays as alignment is perturbed. Five relabeling
doses ($0, 25, 50, 75,$ and $100\%$) and 20 relabeling seeds are therefore fixed
before measurement. At each nonzero dose, the declared fraction of node
identities is selected and bijectively permuted only within its joint
(low-fold, high-fold) stratum. The folds, node covariates, unlabeled graph
topology, and degree multiset are unchanged. More stringently, this
stratification exactly preserves the complete fold-to-fold edge-count matrix
under both frozen assignments, leaving NCut and contact diagnostics invariant.

\begin{table}[!htb]
\centering
\scriptsize
\setlength{\tabcolsep}{3pt}
\begin{tabular}{lrrrrrr}
\toprule
Dataset & 0\% & 25\% & 50\% & 75\% & 100\% & Slope \\
\midrule
London & 3.459 & 1.579 & 1.034 & .972 & .969 & $-1.212$ \\
Boston & 4.425 & 3.202 & 2.564 & 2.267 & 1.976 & $-.783$ \\
India & 3.904 & 2.700 & 2.095 & 1.765 & 1.653 & $-.858$ \\
NatRegimes & 4.571 & 2.565 & 1.797 & 1.544 & 1.465 & $-1.113$ \\
\bottomrule
\end{tabular}
\caption{Fold-contact-preserving alignment-dose mechanism. Entries are median high/low
context ratios across matched pairs and 20 relabeling seeds per nonzero dose.
Slopes regress the pair-level median log ratio on the relabeled fraction.}
\label{tab:alignment-dose}
\end{table}

All 20 pair-level slopes are negative, with a mean of $-1.042$
(bank-level bootstrap 95\% interval $[-1.188,-.896]$). At full relabeling,
the median fraction of observed log separation retained is .307, and all four
dataset medians fall below $2\times$. When relabeling no longer preserves fold
contacts, the four medians drop to .998, 1.095, 1.209, and 1.007.
Contact-preserving relabeling therefore produces partial attenuation, whereas
unrestricted relabeling nearly eliminates the contrast.

\subsection{Profile Resolution Diagnostics}

\paragraph{Five-level resolution diagnosis.}
The candidate banks support a stable two-endpoint contrast, whereas only one of the 20 banks simultaneously supports five
nuisance-matched quantiles spanning at least a $3\times$ endpoint range. Relating the attainable Q90/Q10 ratio to three
pre-outcome bank descriptors shows a strong association with within-bank log-context variance
($\rho=.771$, $p=.0001$), whereas mean patches per fold
($\rho=-.420$, $p=.0655$) and target Moran's $I$
($\rho=-.411$, $p=.0718$) are not statistically significant. Multi-quantile resolution is therefore governed primarily by the context spread remaining after spatial and raw constraints, rather than graph size or target autocorrelation.

\begin{table}[!htb]
\centering
\scriptsize
\setlength{\tabcolsep}{3pt}
\begin{tabular}{lrrrr}
\toprule
Dataset & Q90/Q10 & Log context var. & Patches/fold & 5-level ($\geq3\times$) \\
\midrule
London & 2.188 & .118 & 4.827 & 0/5 \\
Boston & 2.481 & .127 & 4.106 & 0/5 \\
India & 2.324 & .104 & 4.297 & 0/5 \\
NatRegimes & 2.623 & .119 & 4.032 & 1/5 \\
\bottomrule
\end{tabular}
\caption{Five-level resolution diagnostic by dataset. Ratios and bank descriptors are
medians across five bank seeds; the last column counts banks supporting five ordered levels with a $\geq3\times$ endpoint ratio.}
\label{tab:five-level-diagnostic}
\end{table}

\paragraph{Dataset scale.}
Matched-pair medians do not increase with graph size: Boston ($N=506$) and India
($N=521$) attain medians of 4.425 and 3.904, compared with 3.459 on London ($N=4{,}994$) and 4.571 on
NatRegimes ($N=3{,}085$; four-dataset Spearman $\rho=-.40$, $p=.60$), ruling out a simple monotone size dependence across the four graphs.

\paragraph{Larger-graph scalability check.}
On the California Housing graph ($N=20{,}640$, 209,652 directed 8-NN edges,
six covariates), the label-free constructor generates 1,392
deduplicated geometry-feasible candidates at $\gamma=7$ under the standard beam budget,
confirming that candidate-bank construction scales cleanly above $2\times10^4$ nodes and $2\times10^5$ edges.

\subsection{Witness and Fold-Count Robustness}

\paragraph{Stability across propagation witnesses.}
The primary context coordinate uses two increments of the lazy random-walk
operator with $\alpha=.5$. The same candidate assignments are remeasured under
two alternative two-step operators. The symmetric-normalized GCN operator is
\[
\mathbf{P}_{\mathrm{sym}}
=\widetilde D^{-1/2}\widetilde A\widetilde D^{-1/2},
\qquad \widetilde A=A+I,
\]
and the personalized PageRank recurrence is
\[
Z^{(\ell)}=(1-\eta)X+\eta D^{-1}AZ^{(\ell-1)},\qquad \eta=.85.
\]
For each operator, the context representation concatenates
$Z^{(\ell)}-Z^{(\ell-1)}$ for $\ell\in\{1,2\}$ and uses the same feature
preprocessing and 256-feature RFF map (seed 27173) as the primary coordinate.
Candidate assignments and frozen low/high pair identifiers remain fixed.

For every dataset, task seed, and available $\gamma$ bank, Spearman rank
correlations are computed between the alternative and primary candidate scores.
The seed-level $\rho$ in Table~\ref{tab:operator-witness} is the median across
the available $\gamma$ banks; NatRegimes seed 2 has two banks because
$\gamma=5$ exceeds the $.40$ micro-block diameter bound. Across dataset--operator
groups, the bank-level median correlations range from $.881$ to $.978$.
All 40 frozen-pair comparisons, comprising 20 pairs under each of the two
alternative operators, preserve
$D_{\mathrm{ctx}}^{\mathrm{high}}>D_{\mathrm{ctx}}^{\mathrm{low}}$.
The ordering is therefore stable across the tested propagation witnesses,
although their discrepancy scales are not equivalent.

\begin{table*}[!tb]
\centering
\scriptsize
\setlength{\tabcolsep}{2.4pt}
\begin{tabular}{lrllrrrc@{\hspace{14pt}}lrllrrrc}
\toprule
Dataset & Seed & Witness & $\rho$ & Low & High & Ratio & Order &
Dataset & Seed & Witness & $\rho$ & Low & High & Ratio & Order \\
\midrule
London & 0 & PPR-.85 & .977 & .00309 & .01132 & 3.665 & Yes & India & 0 & PPR-.85 & .895 & .03191 & .07325 & 2.296 & Yes \\
London & 0 & Sym-GCN & .982 & .00332 & .00943 & 2.837 & Yes & India & 0 & Sym-GCN & .895 & .03684 & .08280 & 2.247 & Yes \\
London & 1 & PPR-.85 & .982 & .00185 & .00616 & 3.325 & Yes & India & 1 & PPR-.85 & .877 & .03760 & .08543 & 2.272 & Yes \\
London & 1 & Sym-GCN & .980 & .00234 & .00545 & 2.325 & Yes & India & 1 & Sym-GCN & .897 & .03846 & .09436 & 2.454 & Yes \\
London & 2 & PPR-.85 & .979 & .00311 & .01403 & 4.505 & Yes & India & 2 & PPR-.85 & .892 & .02954 & .06457 & 2.186 & Yes \\
London & 2 & Sym-GCN & .975 & .00373 & .01235 & 3.311 & Yes & India & 2 & Sym-GCN & .902 & .02890 & .07180 & 2.485 & Yes \\
London & 3 & PPR-.85 & .977 & .00296 & .01161 & 3.919 & Yes & India & 3 & PPR-.85 & .881 & .02890 & .07850 & 2.716 & Yes \\
London & 3 & Sym-GCN & .978 & .00306 & .01154 & 3.775 & Yes & India & 3 & Sym-GCN & .875 & .02980 & .09194 & 3.085 & Yes \\
London & 4 & PPR-.85 & .975 & .00321 & .01054 & 3.284 & Yes & India & 4 & PPR-.85 & .869 & .03575 & .10225 & 2.860 & Yes \\
London & 4 & Sym-GCN & .978 & .00323 & .01195 & 3.700 & Yes & India & 4 & Sym-GCN & .882 & .03771 & .10493 & 2.783 & Yes \\
\midrule
Boston & 0 & PPR-.85 & .941 & .04625 & .16085 & 3.478 & Yes & NatRegimes & 0 & PPR-.85 & .947 & .00507 & .01423 & 2.807 & Yes \\
Boston & 0 & Sym-GCN & .949 & .04696 & .16927 & 3.605 & Yes & NatRegimes & 0 & Sym-GCN & .954 & .00515 & .01478 & 2.871 & Yes \\
Boston & 1 & PPR-.85 & .934 & .03751 & .11491 & 3.064 & Yes & NatRegimes & 1 & PPR-.85 & .941 & .00345 & .01666 & 4.824 & Yes \\
Boston & 1 & Sym-GCN & .945 & .03692 & .13080 & 3.543 & Yes & NatRegimes & 1 & Sym-GCN & .943 & .00376 & .01933 & 5.144 & Yes \\
Boston & 2 & PPR-.85 & .943 & .03199 & .12050 & 3.767 & Yes & NatRegimes & 2 & PPR-.85 & .953 & .00371 & .01320 & 3.558 & Yes \\
Boston & 2 & Sym-GCN & .953 & .03733 & .12486 & 3.345 & Yes & NatRegimes & 2 & Sym-GCN & .957 & .00415 & .01357 & 3.269 & Yes \\
Boston & 3 & PPR-.85 & .954 & .05318 & .15069 & 2.834 & Yes & NatRegimes & 3 & PPR-.85 & .933 & .00377 & .01707 & 4.522 & Yes \\
Boston & 3 & Sym-GCN & .959 & .05637 & .17535 & 3.111 & Yes & NatRegimes & 3 & Sym-GCN & .950 & .00431 & .01777 & 4.124 & Yes \\
Boston & 4 & PPR-.85 & .949 & .04769 & .13759 & 2.885 & Yes & NatRegimes & 4 & PPR-.85 & .938 & .00458 & .01593 & 3.475 & Yes \\
Boston & 4 & Sym-GCN & .959 & .04861 & .15059 & 3.098 & Yes & NatRegimes & 4 & Sym-GCN & .939 & .00435 & .01729 & 3.977 & Yes \\
\bottomrule
\end{tabular}
\caption{Propagation-witness stability by dataset and primary bank seed.
$\rho$ is the median candidate-bank Spearman correlation with the primary
lazy-random-walk witness over available $\gamma$ values. Low and High are the
alternative-witness scores for the frozen primary pair; no pair is
reselected. ``Order'' records whether High $>$ Low.}
\label{tab:operator-witness}
\end{table*}

\paragraph{Context-witness sensitivity.}
The strict folds are fixed before evaluating a post-selection grid over
$R\in\{128,256,512\}$, $\alpha\in\{.3,.5,.8\}$, and
$L\in\{1,2,3\}$ with held-out RFF seeds 31001, 31013, and 31019. None of the
1,620 maps participates in pair selection. Every map preserves
$D_{\mathrm{ctx}}(\mathrm{high})>D_{\mathrm{ctx}}(\mathrm{low})$; contrast
magnitude is lower for the most diffuse setting ($\alpha=.8,L=3$), so the
witness is stable in ordering rather than invariant in scale.

The primary $(\alpha,L,R)=(.5,2,256)$ setting is the simplest two-step
lazy-diffusion configuration considered and was fixed before downstream
evaluation. The post-selection grid measures witness sensitivity while leaving every
selected task unchanged.

\begin{table}[!htb]
\centering
\scriptsize
\setlength{\tabcolsep}{2.4pt}
\begin{tabular}{lrrrrr}
\toprule
Dataset & \makecell{Def.\\med.} & \makecell{Def.\\min.} & \makecell{Grid\\med.} & \makecell{Grid\\min.} & High$>$low \\
\midrule
London & 3.615 & 2.807 & 3.590 & 1.261 & 405/405 \\
Boston & 4.519 & 3.514 & 3.880 & 2.158 & 405/405 \\
India & 3.780 & 2.511 & 3.334 & 1.796 & 405/405 \\
NatRegimes & 3.788 & 2.852 & 3.661 & 1.950 & 405/405 \\
\bottomrule
\end{tabular}
\caption{Strict-pair witness sensitivity. ``Default'' uses the three held-out
RFF seeds at $(\alpha,L,R)=(.5,2,256)$; ``Grid'' contains 405 map/settings per
dataset. Maps are measurement variants, not independent replicates.}
\label{tab:rff}
\end{table}

\paragraph{Fold count.}
Applying the same nuisance-matching specification at $K\in\{7,10\}$ across all
four datasets and five bank seeds yields strict matches in all 40 candidate banks
(Table~\ref{tab:strict-k-sensitivity}), with 20/20 banks at $K=7$ and 19/20 at
$K=10$ exceeding the $3\times$ benchmark.

\begin{table}[!htb]
\centering
\scriptsize
\setlength{\tabcolsep}{2.8pt}
\begin{tabular}{lcc}
\toprule
Dataset & \makecell{$K=7$ ($\geq3\times$);\\median [range]} &
\makecell{$K=10$ ($\geq3\times$);\\median [range]} \\
\midrule
London & 5/5; 5.412 [4.427, 6.665] & 5/5; 4.340 [3.565, 5.279] \\
Boston & 5/5; 5.214 [3.915, 6.952] & 5/5; 3.754 [3.631, 4.401] \\
India & 5/5; 4.607 [4.365, 5.150] & 4/5; 3.765 [2.601, 4.096] \\
NatRegimes & 5/5; 4.378 [3.740, 5.423] & 5/5; 4.423 [4.244, 4.824] \\
\bottomrule
\end{tabular}
\caption{Multi-seed nuisance-matched fold-count analysis. All 40 banks satisfy the
full-feature raw-distribution and fold-wise constraints. Counts report banks exceeding
$3\times$; medians and ranges include all five
seeds, including the single sub-$3\times$ India $K=10$ pair.}
\label{tab:strict-k-sensitivity}
\end{table}

India seed 3 at $K=10$ ($2.601\times$) is the sole sub-$3\times$ pair and is
retained in all summaries. Because $K=7$ medians exceed $K=10$ in three of four
datasets, attainable contrast varies nonmonotonically with fold count.

\paragraph{Context-only increments versus direct smoothed states.}
To examine why $\psi^{(L)}$ stacks propagation increments $C^{(\ell)}=Z^{(\ell)}-Z^{(\ell-1)}$
rather than direct smoothed features $\mathbf{P}X$ or $[\mathbf{P}X\mathbin{\|}\mathbf{P}^2X]$,
20 context-blind candidate banks are constructed across the four graphs, five seeds,
and the full $\gamma\in\{5,7,10\}$ schedule ($1{,}000$ candidates per $\gamma$-bank,
with raw-balance tie-breaking and context-guided local swaps disabled). Applying identical
20\% tail searches and full raw/geometry calipers, context-only increments find
strict pairs in 19/20 banks without relabeling parity (median selection ratio $2.570\times$;
57/57 held-out 1,024-feature RFF evaluations retaining High $>$ Low) and 18/20
banks under own-representation relabeling parity (median $2.375\times$; 54/54
evaluations retaining High $>$ Low). By contrast, scoring direct $\mathbf{P}X$
or $[\mathbf{P}X\mathbin{\|}\mathbf{P}^2X]$ mixes raw node attributes already
constrained by pairwise raw matching and yields 0/20 strict tail pairs under
either condition across all four graphs.

\paragraph{Construction-time $(\alpha,L)$ sensitivity and execution cost.}
To assess construction-time sensitivity beyond post-selection remeasurement,
candidate banks are rebuilt across all nine combinations of $\alpha\in\{.3,.5,.8\}$
and $L\in\{1,2,3\}$ on each of the four graphs (seed 0, 36 settings). Spearman
rank correlations with the default $(\alpha,L)=(.5,2)$ scores over shared
candidate assignments have median $.976$ (range $[.735,1.000]$, lowest at the
most diffuse setting $\alpha=.8,L=3$). Holding $\gamma=10$ fixed isolates witness
sensitivity and yields strict pairs in 28/36 settings; allowing the declared
$\gamma\in\{5,7,10\}$ schedule yields strict pairs in all 36/36 settings
(Table~\ref{tab:construction-cost-sensitivity}). Executing the complete
three-$\gamma$ pipeline end to end on a single CPU thread per dataset (AMD EPYC
7542, excluding data loading and learner fitting) takes $128.19$--$149.20$\,s
with $745$--$848$\,MiB peak RSS. Fixed-graph propagation uses sparse adjacency
multiplications ($O(L|E|d)$ work before RFF mapping) and micro-block sufficient
statistics rather than dense $N\times N$ diffusion matrices, and the resulting
frozen tasks are amortized across all evaluated models.

\begin{table}[!htb]
\centering
\scriptsize
\setlength{\tabcolsep}{3.0pt}
\begin{tabular}{lrrrrr}
\toprule
Dataset & $\gamma{=}10$ match & $\gamma{\in}\{5,7,10\}$ & Ratio range & Wall (s) & Peak RSS \\
\midrule
London & 9/9 & 9/9 & 3.151--4.781 & 149.20 & 847.8\,MiB \\
Boston & 4/9 & 9/9 & 3.060--5.857 & 138.43 & 745.0\,MiB \\
India & 6/9 & 9/9 & 3.039--4.457 & 128.19 & 776.3\,MiB \\
NatRegimes & 9/9 & 9/9 & 3.685--6.268 & 140.56 & 826.8\,MiB \\
\bottomrule
\end{tabular}
\caption{Construction-time $(\alpha,L)\in\{.3,.5,.8\}\times\{1,2,3\}$ availability (9 settings per dataset) and complete three-$\gamma$ single-thread CPU execution cost.}
\label{tab:construction-cost-sensitivity}
\end{table}

\section{Conditional Predictive Consequences}
\label{sec:predictive}

\paragraph{Context-dose calibration.}
Controlled outcomes establish when structural context variation becomes
predictively consequential. After the nuisance-matched tasks are frozen, for
each of 20 matched pairs and 30 fixed DGP seeds, a standardized linear
raw-node signal is mixed with a context-only diffusion signal residualized
against the complete raw feature matrix. Context strengths are
$0,1/3,2/3,$ and $1$, with fixed Gaussian noise. Ridge($X$) and
Ridge($[X,C]$) are evaluated by pooled OOF RMSE on the same low/high tasks, and
the complete procedure is repeated under an independently relabeled
node--graph alignment. This separates the generated context mechanism from the
observed task outcomes.

\begin{figure*}[!tb]
\centering
\includegraphics[width=.96\linewidth]{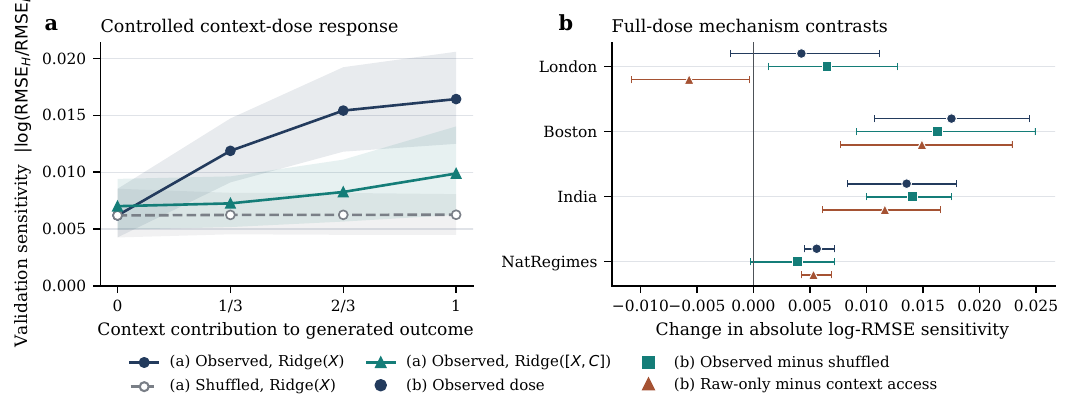}
\caption{Controlled mechanism calibration on the nuisance-matched pairs.
(a) Absolute high/low validation sensitivity as generated outcomes place
increasing weight on graph context; bands are bank-cluster bootstrap 95\%
intervals over the 20 matched pairs. (b) Dataset-level full-dose
contrasts with bank-seed bootstrap intervals. The observed raw-only dose
effect is positive in all four datasets. Relabeling removes the pooled dose
response, while explicit context access attenuates it overall. Outcomes are
generated only after the tasks are frozen, so this experiment calibrates the
mechanism rather than real-world prevalence or effect size.}
\label{fig:context-dose}
\end{figure*}

Table~\ref{tab:context-dose} gives the dataset means. The pooled
full-minus-zero observed effect is .01024 (95\% CI $[.00672,.01396]$);
observed minus relabeled is .01018 $[.00674,.01387]$; and the full-dose
Ridge($X$)-minus-Ridge($[X,C]$) contrast is .00655
$[.00225,.01074]$. Sixteen of 20 pair-level curves increase monotonically across
all four doses. Context access attenuates the pooled response but not the
London response. This heterogeneity anticipates the observed outcomes:
predictive sensitivity depends on the graph, outcome, and information
available to the learner.

\begin{table}[!htb]
\centering
\scriptsize
\setlength{\tabcolsep}{4pt}
\begin{tabular}{lrrr}
\toprule
Dataset & Observed dose & Obs.--relab. & Raw--context \\
\midrule
London & .00425 & .00651 & $-.00568$ \\
Boston & .01753 & .01626 & .01491 \\
India & .01356 & .01408 & .01164 \\
NatRegimes & .00561 & .00387 & .00533 \\
\bottomrule
\end{tabular}
\caption{Context-dose calibration contrasts. Values are changes in absolute
log high/low pooled-OOF RMSE sensitivity. ``Obs.--relab.'' compares dose
effects; ``Raw--context'' compares Ridge($X$) with Ridge($[X,C]$) at full
dose.}
\label{tab:context-dose}
\end{table}

\paragraph{Nuisance-matched ranking response.}
Graph context alters practically separated model choices most clearly in India
in the core panel. Table~\ref{tab:strict-ranking} reports both raw top-1 changes
and changes whose smaller endpoint winner margin is at least 1\% or 3\% of the
best RMSE. London's raw rate is high, but most changes are near ties, while
NatRegimes remains near-null.

\begin{table}[!htb]
\centering
\scriptsize
\setlength{\tabcolsep}{4pt}
\begin{tabular}{lrrr}
\toprule
Dataset & Any top-1 & Margin $\geq1\%$ & Margin $\geq3\%$ \\
\midrule
London & .667 & .067 & .000 \\
Boston & .133 & .067 & .000 \\
India & .533 & .467 & .067 \\
NatRegimes & .400 & .000 & .000 \\
\bottomrule
\end{tabular}
\caption{Ranking response on nuisance-matched pairs. Each row has five split seeds
and three nested model seeds; the model panel is RF, XGB, GCN, and GATv2.}
\label{tab:strict-ranking}
\end{table}

\paragraph{Multiplicity and statistical resolution.}
Among the 16 core dataset--model cells, three hierarchical-bootstrap tests
have unadjusted $p<.05$. Benjamini--Hochberg correction over the four-model panel
retains Boston RF ($-2.36\%$, $q=.0016$) and Boston XGB
($-3.52\%$, $q=.0440$) at $q=.10$, whereas London GCN
($+1.80\%$, $q=.2012$) does not pass FDR control. The exact two-sided bank-seed
sign-flip values are $.0625$, $.125$, and $.1875$, respectively; because five bank
seeds provide coarse exact sign-flip resolution, cellwise
shifts are treated as secondary to margin-aware ranking and mask-population analyses.

\paragraph{Fixed-graph relabeling downstream control.}
The same folds, features, labels, model seeds, and initializations are reused
with three fixed node--graph relabelings. India has an observed
1\%-margin top-1 change rate of .467 and zero under all three relabelings.
Observed-minus-relabeled absolute endpoint effects have split-resampled 95\%
intervals above zero for London GCN (1.47 percentage points), Boston GCN
(1.62), India GCN (4.83), and India GATv2 (2.92). NatRegimes GATv2 is
negative ($-1.48$), and the remaining cells have 95\% intervals spanning zero. The attenuation
identifies graph-specific predictive responses without imposing a common
direction or magnitude across models.

\paragraph{Unselected deployment masks.}
Graph-context variation extends beyond the selected low/high task-bank tails.
Table~\ref{tab:unselected-structure} shows residual context dispersion after
conditioning on patch count and the existing nuisance descriptors. For each
dataset and patch count in $\{3,5,8\}$, all 600 generated masks enter this
structural analysis. Predictive analysis evaluates 90 uniformly sampled masks per dataset (30 per patch-count stratum, partitioned into a 10-mask pilot subsample and an independent 20-mask holdout subsample to test within-stratum sign and permutation stability).

\begin{table}[!htb]
\centering
\scriptsize
\setlength{\tabcolsep}{4pt}
\begin{tabular}{lrrr}
\toprule
Dataset & 3 patches & 5 patches & 8 patches \\
\midrule
London & 8.540 & 7.428 & 9.469 \\
Boston & 6.281 & 6.029 & 7.202 \\
India & 10.321 & 6.480 & 4.644 \\
NatRegimes & 6.422 & 6.102 & 5.925 \\
\bottomrule
\end{tabular}
\caption{Residual context Q90/Q10 ratios among 600 unselected masks per
dataset--patch-count stratum.}
\label{tab:unselected-structure}
\end{table}

\begin{figure*}[!tb]
\centering
\includegraphics[width=.83\linewidth]{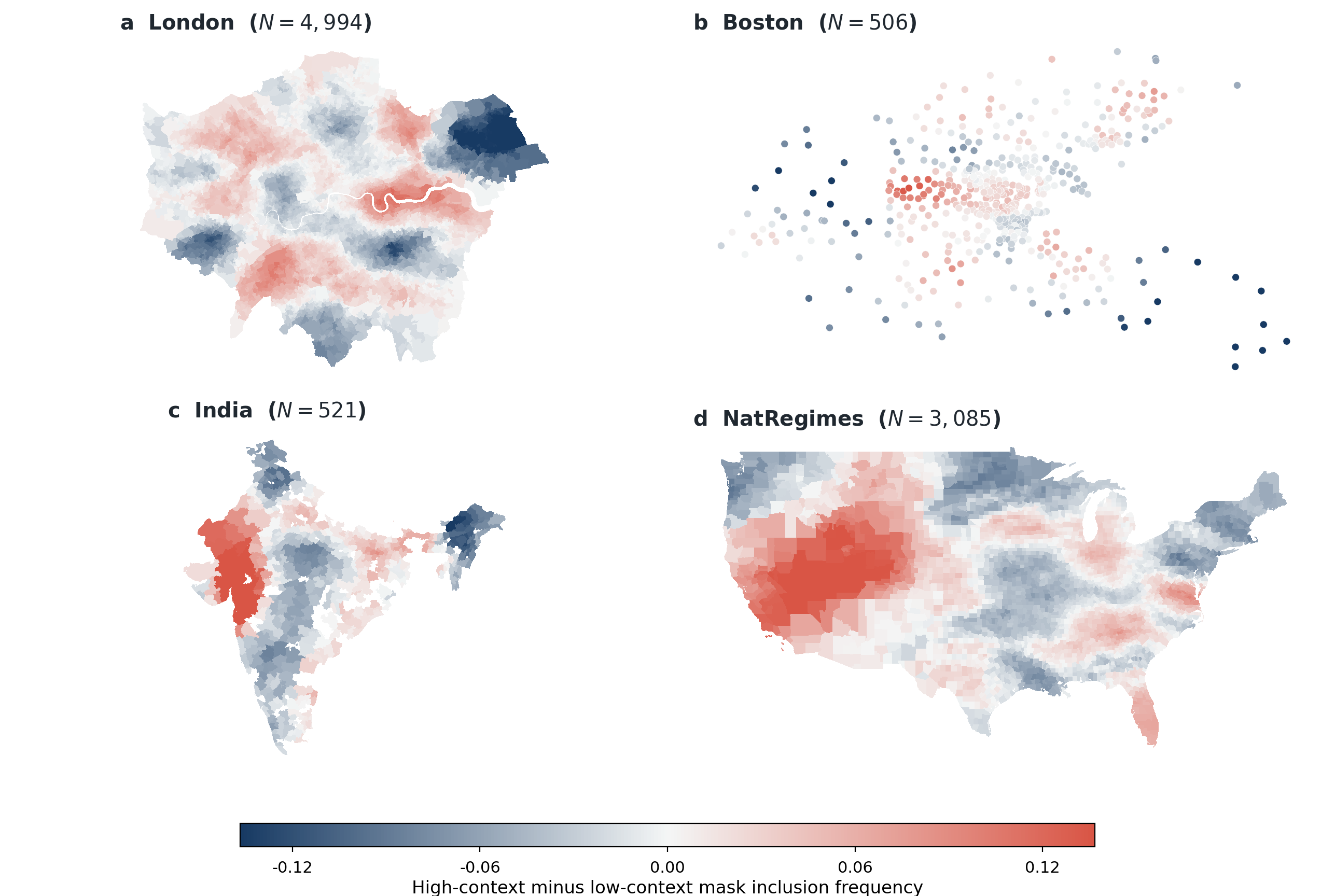}
\caption{Label-free spatial footprint of graph-context variation in the complete deployment-mask populations. Within each dataset and patch-count stratum, the mapped value is a node's inclusion frequency among the upper context tercile minus its frequency among the lower tercile, averaged equally across 3, 5, and 8 patches. Each tail contains 200 of 600 masks per stratum. The structured footprints show that the context coordinate extends beyond one selected task pair.}
\label{fig:context-spatial-footprint}
\end{figure*}

The mask-level risk response is statistically established in Boston and weak or unstable
elsewhere. All four Boston coefficients are positive; XGB and GATv2 pass Holm
correction at .05, while GCN and RF have $q=.0504$ and $.0650$
(Table~\ref{tab:unselected-risk-extension}). Partial context--RMSE associations
condition on patch count and nuisance descriptors, use 5,000 fixed
permutations, and apply Holm correction over 16 dataset--model tests. The
20-mask-per-stratum holdout subsample likewise gives positive coefficients for all four Boston models, with GCN
and GATv2 passing Holm correction. Under a strict split-sample replication criterion requiring
matching pilot and holdout signs, holdout permutation $p<.05$, and
combined Holm $q<.05$, Boston XGB and GATv2 satisfy all three conditions. In India, the
pilot RF and XGB associations reverse sign in the holdout subsample, and no India
holdout coefficient reaches significance; London and NatRegimes remain
near zero. Structural context variation is therefore widespread across admissible masks, whereas a monotone risk
gradient is dataset-dependent.

\begin{table}[!htb]
\centering
\scriptsize
\setlength{\tabcolsep}{3.2pt}
\begin{tabular}{llrrrr}
\toprule
Dataset & Model & $r_{\mathrm{comb}}$ & $q_{\mathrm{comb}}$ &
$r_{\mathrm{ext}}$ & $p_{\mathrm{ext}}$ \\
\midrule
London & RF & -.000 & 1.000 & -.079 & .568 \\
 & XGB & -.070 & 1.000 & -.131 & .332 \\
 & GCN & -.141 & 1.000 & -.226 & .081 \\
 & GATv2 & -.016 & 1.000 & -.127 & .358 \\
Boston & RF & .294 & .0650 & .273 & .030 \\
 & XGB & .304 & .0300 & .290 & .020 \\
 & GCN & .316 & .0504 & .413 & .001 \\
 & GATv2 & .347 & .0128 & .455 & $<.001$ \\
India & RF & .093 & 1.000 & -.131 & .339 \\
 & XGB & .131 & 1.000 & -.105 & .442 \\
 & GCN & .268 & .0960 & .138 & .304 \\
 & GATv2 & .267 & .1122 & .142 & .303 \\
NatRegimes & RF & -.003 & 1.000 & -.070 & .594 \\
 & XGB & -.002 & 1.000 & -.077 & .562 \\
 & GCN & -.023 & 1.000 & -.027 & .830 \\
 & GATv2 & -.005 & 1.000 & -.031 & .806 \\
\bottomrule
\end{tabular}
\caption{Nuisance-adjusted context--RMSE associations across unselected masks.
``Combined'' pools all 30 masks per patch-count stratum; ``Ext.'' evaluates the
independent 20-mask-per-stratum holdout subsample. $q_{\mathrm{comb}}$ is Holm-adjusted
over the 16 combined tests, and $p_{\mathrm{ext}}$ is the stratified
permutation $p$-value on the holdout subsample.}
\label{tab:unselected-risk-extension}
\end{table}

\subsection{Model-Family Analysis}

\begin{table}[!htb]
\centering
\scriptsize
\setlength{\tabcolsep}{3.1pt}
\begin{tabular}{lrrrr}
\toprule
Dataset & Any change & $\geq1\%$ & $\geq3\%$ & Effect range (\%) \\
\midrule
London & .133 & .000 & .000 & $[-.01,\ 3.49]$ \\
Boston & .667 & .333 & .000 & $[-4.80,\ 4.67]$ \\
India & .667 & .400 & .200 & $[-1.11,\ 2.48]$ \\
NatRegimes & .400 & .000 & .000 & $[-.08,\ .73]$ \\
\bottomrule
\end{tabular}
\caption{Twelve-model suite on the nuisance-matched pairs.
Effect range gives the minimum and maximum model-wise mean relative RMSE change.}
\label{tab:expanded-models}
\end{table}

\begin{table*}[!tb]
\centering
\scriptsize
\setlength{\tabcolsep}{4.0pt}
{\renewcommand{\arraystretch}{0.89}
\begin{tabular}{llrrrrr}
\toprule
Dataset & Model & OOF RMSE (low / high) & OOF MAE (low / high) & OOF $R^2$ (low / high) & Mean paired $\Delta$RMSE (\%) & Bank bootstrap 95\% CI (\%) \\
\midrule
London & RF & 8.91 / 8.90 & 7.16 / 7.15 & 0.519 / 0.519 & $-0.01$ & $[-1.76,+1.54]$ \\
 & XGB & 8.94 / 8.98 & 7.09 / 7.10 & 0.515 / 0.511 & $+0.39$ & $[-1.54,+1.97]$ \\
 & MLP & 9.40 / 9.45 & 7.41 / 7.45 & 0.464 / 0.458 & $+0.59$ & $[-0.41,+1.67]$ \\
 & RF+C & 8.64 / 8.66 & 6.87 / 6.90 & 0.547 / 0.545 & $+0.21$ & $[-0.84,+1.33]$ \\
 & XGB+C & 8.52 / 8.56 & 6.69 / 6.71 & 0.560 / 0.555 & $+0.55$ & $[-0.79,+2.08]$ \\
 & MLP+C & 9.14 / 9.36 & 7.08 / 7.19 & 0.493 / 0.468 & $+2.43$ & $[+1.38,+3.50]$ \\
 & GCN & 9.29 / 9.45 & 7.29 / 7.38 & 0.477 / 0.459 & $+1.80$ & $[+0.13,+3.73]$ \\
 & GATv2 & 8.98 / 9.09 & 6.93 / 6.95 & 0.511 / 0.499 & $+1.25$ & $[+0.03,+2.52]$ \\
 & GraphSAGE & 9.16 / 9.31 & 7.20 / 7.30 & 0.491 / 0.475 & $+1.62$ & $[+0.24,+3.09]$ \\
 & APPNP & 11.23 / 11.33 & 9.32 / 9.42 & 0.234 / 0.220 & $+0.95$ & $[-0.53,+2.34]$ \\
 & GIN & 10.12 / 10.46 & 7.79 / 8.01 & 0.378 / 0.336 & $+3.49$ & $[+0.48,+6.15]$ \\
 & GCNII & 9.49 / 9.53 & 7.28 / 7.29 & 0.453 / 0.449 & $+0.55$ & $[-2.47,+3.61]$ \\
\midrule
Boston & RF & 4.53 / 4.42 & 2.94 / 2.89 & 0.757 / 0.768 & $-2.36$ & $[-3.77,-0.94]$ \\
 & XGB & 4.57 / 4.41 & 2.95 / 2.87 & 0.752 / 0.769 & $-3.52$ & $[-5.79,-1.30]$ \\
 & MLP & 4.43 / 4.36 & 2.86 / 2.86 & 0.766 / 0.773 & $-1.52$ & $[-5.18,+1.32]$ \\
 & RF+C & 4.55 / 4.37 & 2.87 / 2.79 & 0.755 / 0.774 & $-3.92$ & $[-5.65,-2.18]$ \\
 & XGB+C & 4.56 / 4.33 & 2.86 / 2.81 & 0.753 / 0.777 & $-4.80$ & $[-10.13,+0.53]$ \\
 & MLP+C & 4.65 / 4.47 & 2.82 / 2.84 & 0.742 / 0.761 & $-3.77$ & $[-9.69,+2.11]$ \\
 & GCN & 6.61 / 6.66 & 4.55 / 4.59 & 0.482 / 0.474 & $+0.92$ & $[-2.68,+3.97]$ \\
 & GATv2 & 6.45 / 6.71 & 4.41 / 4.60 & 0.504 / 0.467 & $+4.67$ & $[-2.40,+11.60]$ \\
 & GraphSAGE & 4.75 / 4.62 & 2.96 / 2.99 & 0.732 / 0.746 & $-2.50$ & $[-8.30,+2.77]$ \\
 & APPNP & 8.36 / 8.49 & 5.90 / 6.06 & 0.172 / 0.146 & $+1.60$ & $[+0.14,+3.46]$ \\
 & GIN & 7.05 / 7.08 & 4.91 / 4.96 & 0.409 / 0.404 & $+0.51$ & $[-4.05,+5.63]$ \\
 & GCNII & 5.04 / 4.89 & 3.11 / 3.11 & 0.698 / 0.716 & $-2.55$ & $[-6.38,+1.91]$ \\
\midrule
India & RF & 0.1301 / 0.1322 & 0.1022 / 0.1043 & 0.398 / 0.379 & $+1.73$ & $[-2.02,+4.98]$ \\
 & XGB & 0.1192 / 0.1199 & 0.0939 / 0.0943 & 0.495 / 0.489 & $+0.73$ & $[-3.17,+3.31]$ \\
 & MLP & 0.0912 / 0.0933 & 0.0698 / 0.0712 & 0.705 / 0.690 & $+2.48$ & $[-1.93,+6.45]$ \\
 & RF+C & 0.1310 / 0.1339 & 0.1057 / 0.1085 & 0.390 / 0.363 & $+2.43$ & $[-2.05,+8.27]$ \\
 & XGB+C & 0.1236 / 0.1245 & 0.0986 / 0.0997 & 0.457 / 0.449 & $+0.85$ & $[-1.72,+4.62]$ \\
 & MLP+C & 0.0929 / 0.0937 & 0.0714 / 0.0725 & 0.693 / 0.688 & $+0.95$ & $[-3.07,+5.86]$ \\
 & GCN & 0.1147 / 0.1148 & 0.0907 / 0.0907 & 0.532 / 0.531 & $+0.29$ & $[-5.19,+5.77]$ \\
 & GATv2 & 0.1146 / 0.1132 & 0.0892 / 0.0888 & 0.533 / 0.544 & $-1.11$ & $[-5.01,+4.07]$ \\
 & GraphSAGE & 0.0980 / 0.0973 & 0.0769 / 0.0763 & 0.658 / 0.664 & $-0.55$ & $[-5.47,+5.12]$ \\
 & APPNP & 0.1571 / 0.1574 & 0.1330 / 0.1332 & 0.123 / 0.120 & $+0.18$ & $[-1.14,+1.52]$ \\
 & GIN & 0.1163 / 0.1185 & 0.0915 / 0.0921 & 0.520 / 0.500 & $+1.94$ & $[-1.51,+5.71]$ \\
 & GCNII & 0.0939 / 0.0954 & 0.0716 / 0.0724 & 0.686 / 0.676 & $+1.69$ & $[-2.33,+5.72]$ \\
\midrule
NatRegimes & RF & 4.89 / 4.92 & 3.21 / 3.23 & 0.458 / 0.451 & $+0.59$ & $[+0.02,+1.25]$ \\
 & XGB & 4.96 / 4.99 & 3.29 / 3.31 & 0.442 / 0.434 & $+0.73$ & $[-0.61,+2.08]$ \\
 & MLP & 4.81 / 4.82 & 3.18 / 3.19 & 0.475 / 0.474 & $+0.13$ & $[-0.59,+0.89]$ \\
 & RF+C & 4.82 / 4.83 & 3.17 / 3.19 & 0.473 / 0.470 & $+0.26$ & $[-0.40,+1.04]$ \\
 & XGB+C & 4.90 / 4.92 & 3.24 / 3.25 & 0.456 / 0.452 & $+0.37$ & $[-0.30,+0.96]$ \\
 & MLP+C & 4.75 / 4.75 & 3.13 / 3.13 & 0.487 / 0.487 & $-0.02$ & $[-0.29,+0.25]$ \\
 & GCN & 5.29 / 5.29 & 3.54 / 3.55 & 0.364 / 0.365 & $-0.08$ & $[-0.34,+0.17]$ \\
 & GATv2 & 4.99 / 5.01 & 3.37 / 3.39 & 0.435 / 0.430 & $+0.46$ & $[-0.73,+1.43]$ \\
 & GraphSAGE & 4.79 / 4.81 & 3.17 / 3.18 & 0.479 / 0.476 & $+0.23$ & $[-0.26,+0.89]$ \\
 & APPNP & 6.53 / 6.53 & 4.79 / 4.80 & 0.031 / 0.032 & $-0.02$ & $[-0.74,+0.83]$ \\
 & GIN & 5.35 / 5.35 & 3.57 / 3.57 & 0.351 / 0.351 & $+0.01$ & $[-0.23,+0.25]$ \\
 & GCNII & 4.76 / 4.77 & 3.13 / 3.14 & 0.485 / 0.485 & $+0.04$ & $[-0.65,+0.73]$ \\
\bottomrule
\end{tabular}
}
\caption{Absolute pooled out-of-fold RMSE, MAE, and $R^2$ on matched low- and high-context tasks across five bank seeds and three nested training seeds ($15$ paired runs per cell; unadjusted bank-cluster bootstrap 95\% bounds).}
\label{tab:absolute-model-metrics}
\end{table*}

Evaluating the full twelve-model suite confirms that predictive sensitivity varies substantially
across architectures and graph-input access. On the same frozen
pairs, the suite compares RF, XGB, and an early-stopped MLP on both raw $X$ and
$[X,\mathbf{P}X,\mathbf{P}^{2}X]$, alongside GCN, GraphSAGE, GATv2, APPNP, GIN, and GCNII, spanning
normalized averaging, learned neighborhood sampling, attention, personalized propagation, injective
aggregation, and initial-residual connections (Table~\ref{tab:expanded-models}, five bank seeds $\times$ three nested model
seeds).

Across the 15 bank-by-seed runs per dataset, India exhibits 6/15 top-1 winner changes
exceeding 1\% and 3/15 exceeding 3\%, while Boston exhibits 5/15
changes exceeding 1\% and none at 3\%. London shows no margin-aware top-1 reversal,
although an average of 6.47/12 models change rank per run, and NatRegimes remains
near zero. These patterns confirm architecture- and task-dependent
sensitivity rather than a uniform high-versus-low difficulty ordering.

\paragraph{Absolute predictive accuracy, dataset heterogeneity, and matched-lag controls.}
Table~\ref{tab:absolute-model-metrics} reports the complete absolute out-of-fold
RMSE, MAE, and $R^2$ on low- and high-context tasks together with paired relative
RMSE changes and bank-bootstrap 95\% intervals across all 48 dataset--model cells
($5\text{ banks}\times3\text{ nested training seeds}=15$ paired units per cell).
Leading models achieve substantive predictive accuracy on every graph (best OOF
$R^2$ of $.560$ on London, $.777$ on Boston, $.705$ on India, and $.487$ on
NatRegimes), confirming that winner reversals in Boston and India arise among
usable predictors rather than near-chance fits. In the core four-model panel, RF
and XGB consume raw covariates $X$ only, whereas RF+C, XGB+C, and MLP+C
consume explicit multi-hop neighborhood covariates.

Cross-dataset differences reflect whether model errors change differentially
across splits rather than target spatial autocorrelation alone. Although London
has the highest target Moran's $I$ ($.761$), adding neighborhood covariates
lowers XGB's OOF RMSE by $4.76\%$ on low-context splits and $4.59\%$ on
high-context splits (and RF's by $2.98\%$ and $2.76\%$); because leading models
benefit similarly at both endpoints, top-1 rankings remain stable. Furthermore,
message-passing models respond differently from lag-augmented MLPs given matched
multi-hop inputs on the same frozen pairs: across independent training-seed
groups, the GNN-minus-full-lag-MLP gap in relative high/low RMSE response
preserves its bank-level sign in 9/10 Boston banks (APPNP and GCNII) and
8--9/10 India banks, with India GCNII exceeding the full-lag MLP by
$+1.66\text{ pp}$ ($95\%$ CI $[+0.05,+3.03]$) and Boston GATv2 exceeding a
matched full-lag readout by $+3.33\text{ pp}$ ($[+1.04,+5.91]$).

\paragraph{Out-of-bank replication on disjoint candidate banks.}
Five newly generated disjoint candidate banks (seeds 10--14) reproduce the Boston ranking attenuation while providing
only two qualifying high-contrast banks on India. Boston exceeds the $3\times$
qualification threshold in all five disjoint banks (ratios 5.070, 5.619, 6.785, 4.142,
and 5.141). India yields strict nuisance matches in all five disjoint banks, but only
seeds 10 (3.189) and 13 (4.214) reach $3\times$ (the remaining ratios are
2.972, 1.901, and 1.871). All construction calipers, model configurations,
training budgets, and margin definitions match those on the primary banks; because India falls short of the three-bank replication criterion, its disjoint-bank results are reported descriptively.

\begin{table}[!htb]
\centering
\scriptsize
\setlength{\tabcolsep}{3.0pt}
{\renewcommand{\arraystretch}{0.93}
\begin{tabular}{llrrrrr}
\toprule
Dataset & Alignment & Qualifying & Runs & Any & $\geq1\%$ & $\geq3\%$ \\
\midrule
Boston & Observed & 5/5 & 15 & .733 & .400 & .067 \\
 & Relabeled & 5/5 & 15 & .533 & .133 & .000 \\
India$^\dagger$ & Observed & 2/5 & 6 & .333 & .167 & .000 \\
 & Relabeled & 2/5 & 6 & .000 & .000 & .000 \\
\bottomrule
\end{tabular}
}
\caption{Disjoint-bank qualification and twelve-model ranking
response. Runs equal qualifying seeds times three model seeds ($^\dagger$India: $<3$ qualifying banks).}
\label{tab:untouched-ranking}
\end{table}

Any-change rates remain sensitive to near ties across twelve models:
at the 1\% margin, paired observed-only versus relabeled-only reversal counts
are 4/0 in Boston and 1/0 in India (with two additional Boston runs changing under
both alignments).

\begin{table}[!htb]
\centering
\scriptsize
\setlength{\tabcolsep}{2.8pt}
{\renewcommand{\arraystretch}{0.93}
\begin{tabular}{lrrrr}
\toprule
Model & Boston & 95\% CI & India & 95\% CI \\
\midrule
RF+C & 1.59 & $[-.50,2.84]$ & $-.21$ & $[-.41,-.00]$ \\
XGB+C & 1.08 & $[-2.25,3.95]$ & 1.26 & $[-.68,3.20]$ \\
MLP+C & 5.48 & $[.82,11.25]$ & $-2.49$ & $[-7.09,2.12]$ \\
GCN & 2.11 & $[-.23,4.87]$ & $-.79$ & $[-1.36,-.22]$ \\
GraphSAGE & 3.11 & $[.62,7.57]$ & 2.15 & $[-.24,4.55]$ \\
GATv2 & $-5.40$ & $[-10.45,-.64]$ & 1.09 & $[.06,2.12]$ \\
APPNP & 1.15 & $[.65,1.68]$ & .74 & $[.14,1.34]$ \\
GIN & 5.68 & $[2.14,9.21]$ & 4.49 & $[4.37,4.62]$ \\
GCNII & 7.32 & $[1.73,13.76]$ & .70 & $[-1.80,3.20]$ \\
\bottomrule
\end{tabular}
}
\caption{Observed-minus-relabeled attenuation in absolute high/low RMSE
response across disjoint banks (percentage points, bank-seed bootstrap
95\% CIs; positive values denote smaller shift after relabeling). Raw-$X$ models are invariant and omitted; India uses two qualifying banks.}
\label{tab:untouched-attenuation}
\end{table}

Boston shows positive attenuation for five graph-dependent families with
intervals above zero, but GATv2 moves in the opposite direction. India contains
positive APPNP, GATv2, and GIN attenuation alongside negative GCN and RF+C
effects. The result is graph-specific and architecturally heterogeneous rather
than a common response shared by every message-passing model.

\subsection{Deployment Decision Value}
\label{sec:final-deployment-value}

Context conditioning has measurable decision value in Boston and an inconclusive
effect in India. The comparison uses the complete nuisance-matched task banks
and 90 independent masks per dataset. A geometry/raw estimator and an otherwise
identical context-conditioned estimator share the same 20-task nuisance
neighborhood and eight inverse-distance-weighted tasks; the latter additionally
matches the target's context-only RFF coordinate.

All 90 masks in each dataset satisfy the declared context and nuisance support.
The median nearest nuisance RMS distance is .838 for Boston and .486 for India,
well below the threshold of three. Table~\ref{tab:final-deployment-value}
reports paired mask-bootstrap inference. All differences report the context-conditioned
estimator minus the geometry/raw baseline; negative values therefore indicate lower
error or regret, whereas positive values indicate higher top-1 accuracy.

\begin{table}[!htb]
\centering
\scriptsize
\setlength{\tabcolsep}{2.2pt}
{\renewcommand{\arraystretch}{0.93}
\begin{tabular}{llrrrr}
\toprule
Dataset & Metric & G/R & +Ctx & Difference & 95\% CI \\
\midrule
Boston & Relative RMSE error & .1991 & .1864 & $-.0128$ & $[-.0258,.0002]$ \\
 & Relative selection regret & .0362 & .0317 & $-.0045$ & $[-.0092,-.0005]$ \\
 & Top-1 accuracy & .5741 & .6185 & $+.0444$ & $[.0000,.0926]$ \\
\midrule
India & Relative RMSE error & .0969 & .0992 & $+.0023$ & $[-.0026,.0073]$ \\
 & Relative selection regret & .0458 & .0433 & $-.0025$ & $[-.0077,.0027]$ \\
 & Top-1 accuracy & .4333 & .4000 & $-.0333$ & $[-.0926,.0259]$ \\
\bottomrule
\end{tabular}
}
\caption{Deployment decision value on 90 independent masks per dataset.
``G/R'' uses geometry and raw descriptors; ``+Ctx'' additionally matches graph
context.}
\label{tab:final-deployment-value}
\end{table}

Boston selection regret falls by .45 percentage points, or 12.4\% relative to
the geometry/raw estimator, with its interval excluding zero. Relative
RMSE-estimation error improves by 1.28 points with an interval ending near
zero, and top-1 accuracy rises by 4.44 points. India is mixed and statistically inconclusive:
regret improves slightly, whereas risk-estimation error and top-1 accuracy
move oppositely. This is evidence that observed target context can have
decision value in a supported task bank, while India defines a mixed boundary.

\subsection{External-Graph and Batch-Inductive Evaluations}
\label{sec:external-inductive}

\paragraph{External fifth-city evaluation.}
Applying the same \gcpcv constructor and 12-model suite to an external
urban regression graph, Tianjin land-surface temperature ($N=10{,}528$ spatial
units, $|E|=65{,}834$ directed edges, $d=15$ covariates, 10 bank seeds), yields
strict nuisance-matched pairs in all 10/10 banks with median
$R_{\mathrm{ctx}}=7.454\times$. Across all 720 model-evaluation endpoints
($10\text{ banks}\times3\text{ seeds}\times2\text{ endpoints}\times12\text{ models}$),
margin-aware ($\geq1\%$) winner changes are $0\%$, showing that profiling scales
above the primary study graphs and can certify stability or expose fragility.

\begin{table}[!htb]
\centering
\scriptsize
\setlength{\tabcolsep}{3.0pt}
{\renewcommand{\arraystretch}{0.92}
\begin{tabular}{llrrrr}
\toprule
Dataset & Model & Low RMSE & High RMSE & Mean $\Delta$ (\%) & Outer RMSE \\
\midrule
Boston & RF & 4.47 & 4.49 & $+0.52$ & 2.96 \\
 & GCN & 6.98 & 7.37 & $+5.60$ & 5.74 \\
 & GATv2 & 6.79 & 7.00 & $+3.54$ & 4.93 \\
 & GraphSAGE & 4.82 & 5.49 & $+13.70$ & 3.26 \\
\midrule
India & RF & 0.1288 & 0.1266 & $-1.63$ & 0.1361 \\
 & GCN & 0.1161 & 0.1207 & $+3.98$ & 0.1124 \\
 & GATv2 & 0.1172 & 0.1219 & $+4.26$ & 0.1026 \\
 & GraphSAGE & 0.0941 & 0.0945 & $+0.39$ & 0.1000 \\
\bottomrule
\end{tabular}
}
\caption{Batch-inductive 5-fold inner OOF and outer unseen-region RMSE across five 20\%-holdout tasks.}
\label{tab:inductive-audit}
\end{table}

\paragraph{Batch-inductive holdout evaluation.}
To test applicability when future prediction regions are absent during validation
design and fitting, five outer three-patch test regions ($\approx20\%$
of nodes, including covariates, edges, and labels) are withheld on Boston and India before
constructing graphs, preprocessing, or running \gcpcv. On the remaining $\approx80\%$
historical subgraphs, the same strict matching specification succeeds in all 10/10 outer tasks
($R_{\mathrm{ctx}}$ range $3.08$--$6.09\times$, median $4.07\times$); when new-node
covariates and 8-NN links arrive at prediction time, all 10/10 frozen pairs
preserve High $>$ Low context ordering ($2.80$--$5.00\times$, median $3.90\times$).
Under strictly inductive 5-fold fitting and early stopping (Table~\ref{tab:inductive-audit}),
graph learners still exhibit heterogeneous high-versus-low OOF responses (Boston GraphSAGE
rises in 5/5 outer tasks with mean $+13.70\%$; India GCN rises in 5/5 outer tasks with $+3.98\%$),
confirming compatibility with batch-inductive workflows without claiming outer-region model-selection gains.

\end{document}